\documentclass[10pt]{article}
\usepackage[T1]{fontenc}
\usepackage[utf8]{inputenc}
\usepackage[letterpaper,top=1in,bottom=1in,left=1.15in,right=1.15in,headheight=19pt]{geometry}
\usepackage{libertinus}            %
\edef\bodyrmfamily{\rmdefault}
\usepackage[scale=0.88]{inter}     %
\renewcommand{\rmdefault}{\bodyrmfamily}

\usepackage[varqu,scaled=0.92]{zi4}%
\usepackage[final,kerning=true]{microtype}
\SetExtraKerning[unit=1em]{encoding=T1,family={Inter-TLF,Inter-LF}}{- = {-90,-90}}
\usepackage{amsmath}
\usepackage{libertinust1math}  %
\usepackage{xcolor}
\usepackage{graphicx}
\usepackage{booktabs,tabularx,multirow,array,makecell}
\usepackage{float}
\usepackage{flafter}           %
\usepackage{placeins}          %
\usepackage{enumitem}
\usepackage{titlesec}
\usepackage{fancyhdr}
\usepackage[font=small,labelfont={bf,sf},labelsep=period,skip=6pt,singlelinecheck=false]{caption}
\usepackage{subcaption}
\usepackage{fontawesome5}
\usepackage[most]{tcolorbox}
\usepackage{tikz}
\usetikzlibrary{arrows.meta,positioning,calc,fit,backgrounds,shapes.misc,decorations.pathreplacing}
\usepackage{pgfplots}
\pgfplotsset{compat=1.18}
\pgfplotsset{/pgf/number format/assume math mode=true,
  xticklabel={\pgfmathprintnumber{\tick}},yticklabel={\pgfmathprintnumber{\tick}}}
\usepgfplotslibrary{groupplots}
\usepackage[numbers,sort&compress]{natbib}
\usepackage{xspace}
\usepackage{relsize}
\usepackage{siunitx}
\usepackage[hidelinks]{hyperref}
\usepackage[capitalise,noabbrev]{cleveref}

\definecolor{accent}{HTML}{1B64BE}    %
\definecolor{ink}{HTML}{191919}
\definecolor{muted}{HTML}{666666}
\definecolor{rule}{HTML}{D4D4D4}
\definecolor{tint}{HTML}{F3F7FC}
\definecolor{sA}{HTML}{257DE0}        %
\definecolor{sB}{HTML}{F47230}        %
\definecolor{sC}{HTML}{00B894}        %
\definecolor{sD}{HTML}{F2A600}        %
\definecolor{padgray}{HTML}{EFEFEF}
\definecolor{failred}{HTML}{C62828}

\hypersetup{colorlinks=true,linkcolor=accent,citecolor=accent,urlcolor=accent,
  pdftitle={Duplex-Qwen3-4B: A Full-Duplex Language Model That Listens While It Speaks},
  pdfauthor={}}
\pdftrailerid{}

\newcommand{\reportauthor}{Aradhye Agarwal}
\newcommand{\modelrepo}{aradhye/duplex-qwen3-4b}
\newcommand{\convrepo}{aradhye/duplex-conversations}
\newcommand{\framesrepo}{aradhye/duplex-frames}
\newcommand{\framesfile}{frames}

\titleformat{\section}{\sffamily\Large\bfseries\color{ink}}{\color{accent}\thesection}{0.7em}{}
\titleformat{\subsection}{\sffamily\large\bfseries\color{ink}}{\color{accent}\thesubsection}{0.6em}{}
\titleformat{\subsubsection}{\sffamily\normalsize\bfseries\color{ink}}{\thesubsubsection}{0.5em}{}
\titleformat{\paragraph}[runin]{\sffamily\normalsize\bfseries\color{ink}}{}{0pt}{}[.]
\titlespacing*{\section}{0pt}{1.6em plus 0.4em}{0.7em}
\titlespacing*{\subsection}{0pt}{1.2em plus 0.3em}{0.5em}
\titlespacing*{\paragraph}{0pt}{0.6em}{0.6em}

\renewcommand{\headrulewidth}{0.4pt}

\renewcommand{\headrule}{\nointerlineskip\hbox to\headwidth{\color{rule}\leaders\hrule height \headrulewidth\hfill}}
\fancypagestyle{titlepage}{\fancyhf{}\renewcommand{\headrulewidth}{0pt}
  \fancyfoot[C]{\sffamily\footnotesize\color{muted}\thepage}}

\setlist{itemsep=2pt,topsep=4pt,parsep=0pt,leftmargin=1.4em}
\renewcommand{\arraystretch}{1.12}
\newtcolorbox{abstractbox}{enhanced,colback=tint,colframe=tint,boxrule=0pt,arc=3pt,
  left=14pt,right=14pt,top=10pt,bottom=10pt,
  title={\sffamily\bfseries\small ABSTRACT},coltitle=accent,attach title to upper={\par\vspace{3pt}},
  fontupper=\small}

\newtcolorbox{takeaway}[1][Takeaway]{enhanced,colback=white,colframe=rule,boxrule=0.6pt,arc=2pt,
  borderline west={2.5pt}{0pt}{accent},left=10pt,right=8pt,top=5pt,bottom=5pt,
  fontupper=\small,before skip=8pt,after skip=8pt,
  title={\sffamily\bfseries\footnotesize\MakeUppercase{#1}},coltitle=accent,colbacktitle=white,
  attach title to upper={\enspace}}

\newtcolorbox[auto counter,crefname={Example}{Examples}]{transcript}[3][]{enhanced,colback=white,colframe=rule,boxrule=0.6pt,arc=3pt,
  left=8pt,right=8pt,top=4pt,bottom=4pt,before skip=6pt,after skip=8pt,
  title={\sffamily\bfseries\small\textcolor{accent}{Example \thetcbcounter}\quad #2\hfill\mdseries\footnotesize\color{muted}#3},
  colbacktitle=tint,coltitle=ink,toptitle=3pt,bottomtitle=3pt,fontupper=\small,
  breakable,pad at break*=3pt,
  title after break={\sffamily\bfseries\small\textcolor{accent}{Example \thetcbcounter}\quad\mdseries\footnotesize\color{muted}continued},
  #1}

\newcommand{\spk}[1]{\ifx A#1\textcolor{sA}{\sffamily\bfseries A}\else\textcolor{sB}{\sffamily\bfseries B}\fi}
\newcommand{\tl}[4]{\noindent\makebox[5.6em][l]{\ttfamily\footnotesize\color{muted}#2--#3}\makebox[1.3em][l]{\spk{#1}}%
  \parbox[t]{\dimexpr\linewidth-6.9em\relax}{\raggedright #4}\par\vskip 1pt\relax}
\newcommand{\tlo}[4]{\tl{#1}{#2}{#3}{\colorbox{padgray}{\sffamily\scriptsize\color{muted}OVERLAP}\enspace #4}}
\newcommand{\tlskip}[1]{\noindent\makebox[5.6em][l]{}{\footnotesize\itshape\color{muted}#1}\par\vskip 1pt\relax}
\newcommand{\note}[1]{\par\unskip\nopagebreak\vspace{4pt}\leavevmode{\footnotesize\color{muted}\faInfoCircle\enspace #1}}

\newcommand{\model}{Duplex-Qwen3-4B\xspace}
\DeclareRobustCommand{\tokname}[1]{\ifmmode\text{\sffamily\upshape\smaller #1}\else{\sffamily\upshape\smaller #1}\fi}
\newcommand{\PAD}{\tokname{PAD}\xspace}
\newcommand{\EPAD}{\tokname{EPAD}\xspace}
\newcommand{\START}{\tokname{START}\xspace}
\newcommand{\WORD}{\tokname{WORD}\xspace}
\newcommand{\code}[1]{\texttt{#1}}
\newcommand{\casecode}[1]{\textsf{\small #1}}
\newcolumntype{L}{>{\raggedright\arraybackslash}X}
\newcolumntype{C}{>{\centering\arraybackslash}X}

\begin{document}

\thispagestyle{titlepage}
\vspace*{\stretch{0.6}}
\begin{center}
{\sffamily\small\color{accent}\textbf{TECHNICAL REPORT}}\par
\vspace{0.55cm}
{\sffamily\fontsize{25}{30}\selectfont\bfseries\color{ink} Duplex-Qwen3-4B}\par
\vspace{0.22cm}
{\sffamily\fontsize{14.5}{18}\selectfont\color{ink!80} A Full-Duplex Language Model That Listens While It Speaks}\par
\vspace{0.5cm}
{\large \reportauthor}\par
\vspace{0.35cm}
{\small\sffamily
\faCube\enspace\href{https://huggingface.co/\modelrepo}{Model}\qquad
\faDatabase\enspace\href{https://huggingface.co/datasets/\convrepo}{Conversations}\qquad
\faTable\enspace\href{https://huggingface.co/datasets/\framesrepo}{Training frames}}\par
\end{center}

\vspace{0.25cm}
\begin{abstractbox}
Spoken conversation is not a sequence of turns. People start before the other has finished, stop when they are
interrupted, say ``mm-hmm'' without taking the floor, and wait through a pause when a sentence is unfinished.
We present \textbf{Duplex-Qwen3-4B}, a full-duplex language model built from \texttt{Qwen3-4B-Instruct-2507}
that runs on an 80\,ms clock. In every frame it reads one token from the other side, whose words arrive as they
are heard, and writes one of its own, either a word piece or silence. A factored output head separates \emph{when}
to speak from \emph{what} to say. The model is trained on \textbf{4,237 synthetic conversations (65.8\,h)} written
from a registry of \textbf{397 turn-taking cases}, spoken with TTS and force-aligned so that every word has a time,
plus 1,000 synthetic collisions; no action in the data depends on words the speaker could not yet have heard.
Every conversation is trained from both sides, so one checkpoint plays the assistant or the user, and two copies
can talk to each other in \textbf{self-play}. Told to speak first, the model starts within 1\,s in 99--100\% of
held-out openings; told to wait, it never does. In self-play it settles simultaneous starts with spoken backoffs and
follows spoken timing rules. Because its input and output are token streams on a speech-rate clock, it is designed
as the backbone of an \textbf{open-source full-duplex speech-to-speech model}. We release the weights and both
datasets.
\end{abstractbox}

\vspace{0.3cm}
\begingroup %
\begin{center}
\def\sm{\fontsize{5.6}{6.6}\selectfont}\def\nohyph{\hyphenpenalty=10000\relax}
\begin{tikzpicture}[font=\sffamily\scriptsize,>={Latex[length=1.5mm]},
  tr/.style={draw=sA,line width=0.6pt,fill=sA!9,rounded corners=2.5pt,align=center,inner sep=3pt},
  fz/.style={draw=rule,line width=0.6pt,fill=padgray,rounded corners=2.5pt,align=center,inner sep=3pt},
  ar/.style={->,line width=0.55pt,color=ink!70},
  small/.style={font=\sffamily\fontsize{5.6}{6.6}\selectfont},
  ptitle/.style={anchor=base west,font=\sffamily\footnotesize,inner sep=0pt},
  quote/.style={align=left,inner sep=0pt,text=ink,font=\sffamily\scriptsize,execute at begin node=\nohyph},
  flagA/.style={sA,line width=0.6pt},
  flagB/.style={sB,line width=0.6pt}]

  \node[ptitle] at (0,2.55) {\textbf{\textcolor{accent}{(a)}}\enspace One step per 80\,ms frame};
  \node[tr,minimum width=1.85cm,minimum height=0.66cm] (heard) at (0.95,-2.0) {$U[x_t]$\\[-1pt]{\sm token heard now}};
  \node[fz,minimum width=1.85cm,minimum height=0.66cm] (own) at (3.1,-2.0) {$E[y_{t-1}]$\\[-1pt]{\sm own last token}};
  \node[circle,draw=ink!70,line width=0.55pt,inner sep=1pt] (sum) at (2.02,-1.15) {$+$};
  \node[fz,minimum width=4.0cm,minimum height=0.98cm] (lm) at (2.02,-0.12) {};
  \node[align=center,font=\sffamily\footnotesize] at (2.02,0.04) {\faSnowflake\ \textbf{Qwen3-4B}\enspace\textcolor{sA}{+ \faFire\ LoRA}};
  \node[small,text=muted] at (2.02,-0.38) {frozen base, trained adapters};
  \node[tr,minimum width=1.85cm,minimum height=0.66cm] (th) at (0.95,1.07) {\textbf{when}\\[-1pt]{\sm\tokname{PAD}\,/\,\tokname{EPAD}\,/\,\tokname{WORD}}};
  \node[fz,minimum width=1.85cm,minimum height=0.66cm] (wh) at (3.1,1.07) {\textbf{what}\\[-1pt]{\sm word piece}};
  \node[font=\sffamily\footnotesize] (y) at (2.02,1.95) {$y_t$};
  \draw[ar] (heard.north) |- (sum.west);
  \draw[ar] (own.north) |- (sum.east);
  \draw[ar] (sum) -- (lm.south);
  \draw[ar] (lm.north -| th) -- (th.south);
  \draw[ar] (lm.north -| wh) -- (wh.south);
  \draw[ar] (th.north) |- (y.west);
  \draw[ar] (wh.north) |- (y.east);
  \draw[ar,dashed,color=muted] (y.north) -- ++(0,0.14) -| (4.33,-2.0)
    node[pos=0.62,small,text=muted,rotate=90,above,inner sep=1.5pt] {fed back next frame} -- (own.east);
  \node[small,anchor=west,text=muted] at (-0.05,-2.62) {\textcolor{sA}{\faFire}\ trained\quad\faSnowflake\ frozen};

  \begin{scope}[xshift=5.25cm]
  \def\s{0.279}   %
  \def\yA{0.42}\def\yB{-0.62}
  \node[ptitle] at (-0.3,2.55) {\textbf{\textcolor{accent}{(b)}}\enspace Two copies in self-play\enspace\textcolor{muted}{held-out prompts, first 36\,s}};
  \fill[padgray] (29.2*\s,2.55) rectangle (30.9*\s,2.72);
  \node[small,anchor=base west,text=muted] at (31.1*\s,2.55) {both speaking};
  \node[anchor=east,text=sA,font=\sffamily\footnotesize\bfseries] at (-0.08,\yA) {A};
  \node[anchor=east,text=sB,font=\sffamily\footnotesize\bfseries] at (-0.08,\yB) {B};
  \draw[rule,line width=0.5pt] (0,\yA) -- (36*\s,\yA);
  \draw[rule,line width=0.5pt] (0,\yB) -- (36*\s,\yB);
  \foreach \a/\b in {11.68/14.08,27.04/27.92}{\fill[padgray] (\a*\s,\yB-0.27) rectangle (\b*\s,\yA+0.27);}
  \foreach \a/\b in {0.24/2.88,8.32/14.08,15.84/18.80,21.28/25.84,27.04/27.92,31.76/33.20}{
    \fill[sA,rounded corners=1.2pt] (\a*\s,\yA-0.13) rectangle (\b*\s,\yA+0.13);}
  \foreach \a/\b in {3.52/7.44,11.68/15.28,20.24/21.04,26.00/28.08,33.84/35.12}{
    \fill[sB,rounded corners=1.2pt] (\a*\s,\yB-0.13) rectangle (\b*\s,\yB+0.13);}
  \node[quote,anchor=south west,text width=3.7cm] (a1) at (0.24*\s+0.08,\yA+0.32)
    {``Hi Priya, it's Milo.\\What's on your mind?''\\[1pt]\textcolor{muted}{opens at 0.24\,s, as its prompt says}};
  \draw[flagA] ([xshift=-0.08cm]a1.north west) -- ([xshift=-0.08cm]a1.south west) -- ++(0,-0.19);
  \node[quote,anchor=south west,text width=2.95cm] (a2) at (15.84*\s+0.08,\yA+0.32)
    {``I can't set that for you, but I can help you word a reminder.''\\[1pt]\textcolor{muted}{declines, offers to help}};
  \draw[flagA] ([xshift=-0.08cm]a2.north west) -- ([xshift=-0.08cm]a2.south west) -- ++(0,-0.19);
  \node[quote,anchor=south east,align=right,text width=1.65cm] (a3) at (33.20*\s-0.08,\yA+0.32)
    {\textbf{``Sorry, did I cut you off?''}\\[1pt]\textcolor{muted}{it talked over B}};
  \draw[flagA] ([xshift=0.08cm]a3.north east) -- ([xshift=0.08cm]a3.south east) -- ++(0,-0.19);
  \node[quote,anchor=north west,text width=3.1cm] (b1) at (11.68*\s+0.08,\yB-0.32)
    {``Can you set a reminder for the \dots\ call with the bank?''\\[1pt]\textcolor{muted}{starts while A is talking}};
  \draw[flagB] ([xshift=-0.08cm]b1.south west) -- ([xshift=-0.08cm]b1.north west) -- ++(0,0.19);
  \node[quote,anchor=north east,align=right,text width=1.35cm] (b2) at (28.08*\s-0.08,\yB-0.32)
    {``Oh, and I'm getting''\\[1pt]\textcolor{muted}{cut off}};
  \draw[flagB] ([xshift=0.08cm]b2.south east) -- ([xshift=0.08cm]b2.north east) -- ++(0,0.19);
  \node[quote,anchor=north east,align=right,text width=1.3cm] (b3) at (35.12*\s-0.08,\yB-0.32)
    {\textbf{``No, no, you go on.''}};
  \draw[flagB] ([xshift=0.08cm]b3.south east) -- ([xshift=0.08cm]b3.north east) -- ++(0,0.19);
  \draw[rule,line width=0.4pt] (0,-2.3) -- (36*\s,-2.3);
  \foreach \t in {0,5,...,35}{\draw[rule] (\t*\s,-2.3) -- (\t*\s,-2.37); \node[small,text=muted,anchor=north] at (\t*\s,-2.37) {\t\,s};}
  \end{scope}
\end{tikzpicture}
\end{center}

\vspace{-0.25cm}

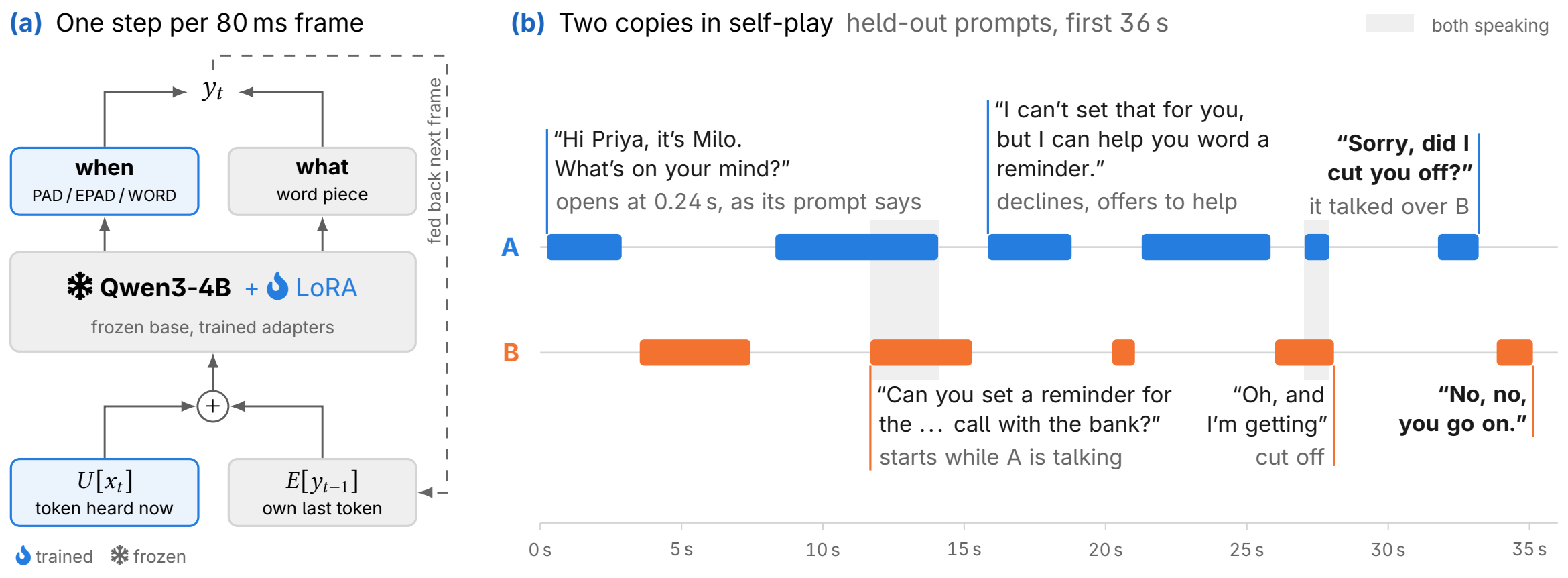
\captionof{figure}{\textbf{\model at a glance.} (a)~In every 80\,ms frame the model reads the other side's token and its
own previous token, and a small head decides \emph{when} to speak before the LLM's own head picks \emph{what} to say.
(b)~Two copies of the checkpoint talk to each other, one with the assistant's prompt and one with the user's, each
hearing the other's words 160\,ms after they are written. Both sides start before the other has finished; the
assistant declines a request it cannot carry out and notices when it has talked over the user (\cref{tr:m04176}).}
\label{fig:teaser}
\par\endgroup

\vspace*{\stretch{2}}

\newpage
{\hypersetup{linkcolor=ink}
\setcounter{tocdepth}{2}
\begingroup\small
\tableofcontents
\endgroup}
\vspace{0.6cm}
\begin{figure}[h]
\centering
\begin{tikzpicture}[x=0.632cm,y=1cm,font=\sffamily\footnotesize,
  cell/.style={rounded corners=1.2pt,draw=none,fill=padgray},
  utok/.style={rounded corners=1.2pt,draw=sB,line width=0.55pt,fill=sB!12},
  atok/.style={rounded corners=1.2pt,draw=sA,line width=0.55pt,fill=sA!12},
  etok/.style={rounded corners=1.2pt,draw=none,fill=sA!55}]
  \def\N{20}
  \node[anchor=east,align=right,text=muted] at (-0.2,0)    {user speech};
  \node[anchor=east,align=right]            at (-0.2,-0.75) {\textbf{in:} user token $x_t$};
  \node[anchor=east,align=right]            at (-0.2,-1.5)  {\textbf{out:} model token $y_t$};
  \node[anchor=east,align=right,text=muted] at (-0.2,-2.25) {model speech};
  \foreach \a/\b/\w in {0/2/Is,2/4/it,4/8/far?}{
    \fill[sB!22,rounded corners=2pt] (\a+0.05,-0.2) rectangle (\b-0.05,0.2);
    \node at ({(\a+\b)/2},0) {\w};}
  \foreach \f in {0,...,19}{\fill[cell] (\f+0.06,-0.95) rectangle (\f+0.94,-0.55);}
  \foreach \f/\t in {2/Is,4/it,9/far,10/?}{
    \draw[utok] (\f+0.06,-0.95) rectangle (\f+0.94,-0.55); \node at (\f+0.5,-0.75) {\t};}
  \foreach \f in {0,...,19}{\fill[cell] (\f+0.06,-1.7) rectangle (\f+0.94,-1.3);}
  \foreach \f in {12,15}{
    \fill[etok] (\f+0.06,-1.7) rectangle (\f+0.94,-1.3);
    \node[text=white,font=\sffamily\fontsize{5.2}{6}\selectfont\bfseries] at (\f+0.5,-1.5) {EPAD};}
  \foreach \f/\t in {13/No,14/{,},16/it,17/'s,18/close,19/.}{
    \draw[atok] (\f+0.06,-1.7) rectangle (\f+0.94,-1.3); \node[font=\sffamily\fontsize{5.8}{6}\selectfont] at (\f+0.5,-1.5) {\t};}
  \foreach \a/\b/\w in {13/15/{No,},16/18/{it's},18/20/{close.}}{
    \fill[sA!22,rounded corners=2pt] (\a+0.05,-2.45) rectangle (\b-0.05,-2.05);
    \node at ({(\a+\b)/2},-2.25) {\w};}
  \draw[-{Latex[length=1.6mm]},muted,line width=0.5pt] (7.95,-0.21) to[out=-60,in=110] (9.35,-0.54);
  \node[anchor=west,text=muted,font=\sffamily\scriptsize] at (8.25,0) {each word arrives as a token 40\textendash 200\,ms after it ends};
  \draw[decorate,decoration={brace,amplitude=3pt,mirror},muted] (12.08,-1.76) -- (13.92,-1.76);
  \node[text=muted,font=\sffamily\scriptsize,anchor=east] at (12.0,-1.9) {announce, then speak};
  \draw[rule,line width=0.5pt] (0,-2.75) -- (\N,-2.75);
  \foreach \f/\s in {0/0,5/0.4,10/0.8,15/1.2,20/1.6}{
    \draw[rule] (\f,-2.75) -- (\f,-2.82);
    \node[text=muted,anchor=north,font=\sffamily\scriptsize] at (\f,-2.82) {\s\,s};}
  \node[text=muted,anchor=north east,font=\sffamily\scriptsize] at (-0.2,-2.82) {frame clock (80\,ms)};
  \begin{scope}[shift={(0.3,-3.5)},font=\sffamily\scriptsize]
    \fill[cell] (0,-0.12) rectangle (0.5,0.12); \node[anchor=west] at (0.6,0) {\PAD (silence)};
    \fill[etok] (4.0,-0.12) rectangle (4.5,0.12); \node[anchor=west] at (4.6,0) {\EPAD (a word comes next)};
    \draw[atok] (10.1,-0.12) rectangle (10.6,0.12); \node[anchor=west] at (10.7,0) {model word piece};
    \draw[utok] (14.7,-0.12) rectangle (15.2,0.12); \node[anchor=west] at (15.3,0) {user word piece};
  \end{scope}
\end{tikzpicture}
\caption{\textbf{Two token channels on one clock.} Every 80\,ms frame the model reads one token from
the other speaker and writes one of its own. A user word enters the input channel as text shortly after
it has been spoken. The model's output is \PAD for silence, \EPAD to announce that a word starts on the next
frame, or a word piece of the LLM's vocabulary. The input embedding at frame $t$ is the
sum of the user token $x_t$ and the model's own previous output $y_{t-1}$, so the model hears the other side
while it speaks. The same layout serves either role: swap which voice sits on which channel.}
\label{fig:frames}
\end{figure}
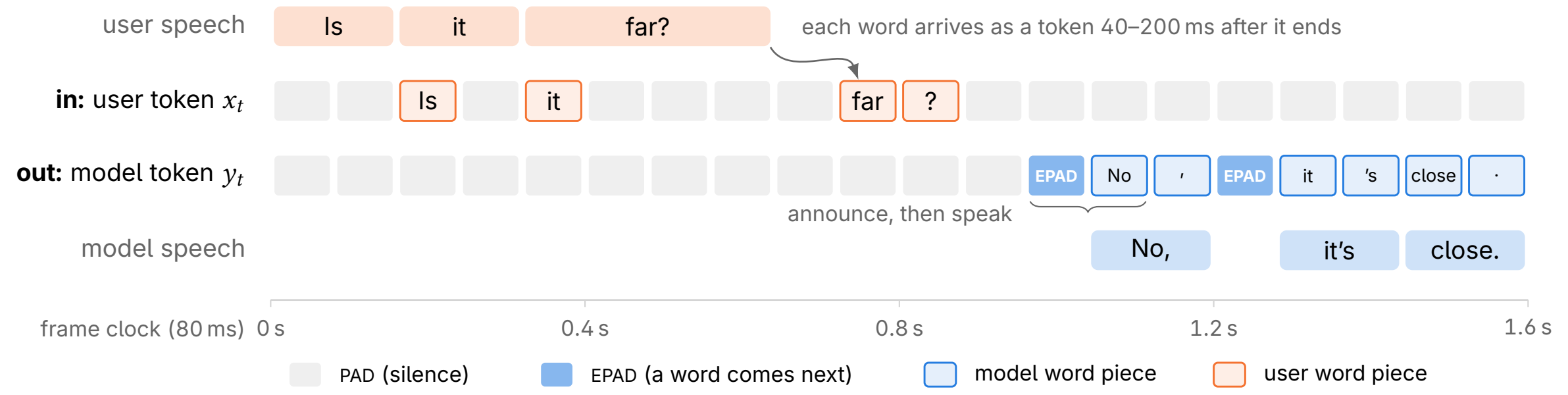

\newpage
\section{Introduction}
\label{sec:intro}

Most voice assistants are turn-based. A voice activity detector decides that the user has finished, the
system transcribes the turn, a language model writes a reply, and a speech synthesiser reads it out. The
model never acts while the other person is speaking, so it cannot do much of what people do in
conversation. People reply about 130\,ms after the other person stops, and a third of floor changes start
before the other person has finished (\S\ref{sec:timing}). Listeners say ``mm-hmm'' without taking the
floor, speakers stop when they are interrupted, and a listener waits through a long pause when a sentence
is clearly unfinished. Two people who start at the same moment quickly settle who goes on, sometimes
with a few words (``Sorry, go on.'' / ``No, you go.''). A \emph{full-duplex} model listens and speaks
at the same time, so it can make all of these decisions while the conversation is happening.

Recent full-duplex systems model audio directly~\citep{nguyen2023dgslm,defossez2024moshi,veluri2024syncllm,ma2024lslm}.
That couples two hard problems. One is \emph{when} to speak: start, wait, stop, yield or back off. The other is \emph{how} to sound:
the acoustics and prosody of speech. This report addresses the first problem on its own. \model
is a language model that runs on an 80\,ms clock with two token channels (\cref{fig:frames}). In every
frame it reads one token from the other speaker, whose words arrive as they are heard, and writes one
token of its own, which is either a word piece or silence. Text is the narrowest interface to speech in
both directions. It can be fed by a streaming recogniser or by a speech encoder, and the model's
output can drive a streaming synthesiser or condition an audio decoder. Studying timing at the token level
lets us train on precisely timed synthetic conversations, test the model in self-play, and keep the
knowledge and instruction following of a strong instruction-tuned LLM.

The model is \texttt{Qwen3-4B-Instruct-2507}~\citep{qwen3} with LoRA adapters~\citep{hu2021lora} and a
few new parameters. Its vocabulary head is frozen and used only on frames where the model speaks. A
separate three-way head decides between silence, an announcement that a word follows, and a word. We train
it on conversations from a data pipeline built for turn-taking. A registry of 397 cases is turned
into scripts by a writer LLM, and code draws the exact timings from distributions
measured on real telephone conversations~\citep{godfrey1992switchboard}. The scripts are spoken with TTS,
checked with a recogniser and force-aligned, so every word has a time. Every conversation is trained from
both sides, so one checkpoint can be either the assistant or the user. Two copies can therefore talk to each
other, and this self-play is our main evaluation tool.

\paragraph{Contributions}
\begin{itemize}
  \item \textbf{A frame-synchronous LLM with a factored output head} (\S\ref{sec:model}). Timing and content
  are predicted separately, so the LLM's frozen vocabulary head is only used on frames that carry a word.
  An \EPAD token, as in Moshi's text stream, announces each word one frame early, and a trainable copy of the
  embedding table keeps the two channels apart.
  \item \textbf{A data pipeline for turn-taking} (\S\ref{sec:data}): 397 cases in 25 families, timing drawn
  from real conversations, a rule that no action may depend on words the speaker has not yet heard, and 1,000
  synthetic collisions. It produces 4,237 conversations (65.8\,h) with a time for every word.
  \item \textbf{Controllable openings and self-play} (\S\ref{sec:results}). A line in the system prompt sets who
  speaks first; the model follows it in 99--100\% of held-out openings. Two copies settle simultaneous starts
  with spoken backoffs, and the model follows spoken timing rules.
  \item \textbf{An open backbone for full-duplex speech-to-speech} (\S\ref{sec:backbone}). We release the
  weights, the conversation timelines with a time for every word, and the training frames on the Hugging Face Hub
  (\S\ref{sec:release}). Speech front and back ends attach to the two token channels without retraining the core.
\end{itemize}

\subsection{Related work}
\label{sec:related}
\paragraph{Full-duplex spoken dialogue models}
dGSLM~\citep{nguyen2023dgslm} generates both channels of a spoken dialogue from discrete speech units with a
dual-tower transformer. It learns turn-taking, overlap and backchannels from two-channel audio, but has no
text and no knowledge. Moshi~\citep{defossez2024moshi} models the user's and its own audio streams in parallel.
It predicts time-aligned text tokens as an ``inner monologue'' before its own audio tokens, which inspired our
view of text as the first stage of a speech model. SyncLLM~\citep{veluri2024syncllm} adds time information to an LLM so that it
runs in sync with a real-time clock, and trains it mostly on spoken dialogue synthesised from text
dialogue. LSLM~\citep{ma2024lslm} adds a listening channel to a speaking model and compares ways of fusing
the two. Our model differs in two ways. It is a text-level model on a fixed clock, and it keeps the base LLM's
vocabulary head frozen and separate from the timing decision.

\paragraph{Data and evaluation}
Real two-channel conversational speech is scarce. It rarely contains an assistant that follows instructions,
and it never shows the hidden reason behind a speaker's choice of timing. Sun et al.~\citep{sun2026harness} synthesise
full-duplex conversations with a harness of scenario prompts, LLM-written scripts, TTS and placement on a
timeline. Our pipeline follows the same plan, with the changes listed in \S\ref{sec:data}.
Full-Duplex-Bench~\citep{lin2025fdb} evaluates pause handling, backchannels, smooth turn-taking and
interruptions. It takes speech in and out, so it applies to speech systems built on this model rather than to the
text-level model itself (\S\ref{sec:limitations}).

\section{Model}
\label{sec:model}

\subsection{Two channels on one clock}
A conversation is cut into 80\,ms frames. At frame $t$ the model receives one token $x_t$ from the other
speaker and emits one token $y_t$ of its own (\cref{fig:frames}). The other speaker's words are written into
$x$ as text: each word's tokens start on the frame after the word has been heard, one token per frame. Frames
with nothing new carry a learned \emph{user pad}. The model's output $y_t$ is one of
\begin{itemize}
  \item \PAD: silence;
  \item \EPAD: silence, and a word starts on the next frame;
  \item a word piece $w$ from the base LLM's vocabulary $\mathcal{V}$ (151,936 entries).
\end{itemize}
A word is said on the frames that carry its tokens, so speaking rate and pauses are visible in the token
stream. Conversational English runs at about 230 words per minute (\S\ref{sec:timing}), or 3.8 words per second
against 12.5 frames per second, so one token per frame is enough for one speaker.

\subsection{Input}
The two channels are summed into one input vector per frame:
\begin{equation}
  \mathbf{e}_t \;=\; U[x_t] \;+\; A[y_{t-1}],
  \qquad
  A[y] = \begin{cases} E[y] & y \in \mathcal{V}\\ \mathbf{s}_y & y \in \{\PAD,\EPAD,\START\}\end{cases}
  \label{eq:input}
\end{equation}
where $E$ is the base model's (frozen) embedding table, $\mathbf{s}$ are three new vectors, and \START stands in
for $y_0$. The other speaker's tokens use $U$, a trainable copy of $E$, because a sum of two
embeddings has no order. If both channels used $E$, ``you'' from the user and ``you'' from the model would
look the same. $U$ is also where a speech front end connects (\S\ref{sec:backbone}). \PAD and
\START start at zero, so a silent model adds nothing to the frame and the LLM sees the user token alone. The
system prompt is fed first as an ordinary ChatML~\citep{qwen3} system turn, followed by an assistant header. Frames
begin after that.

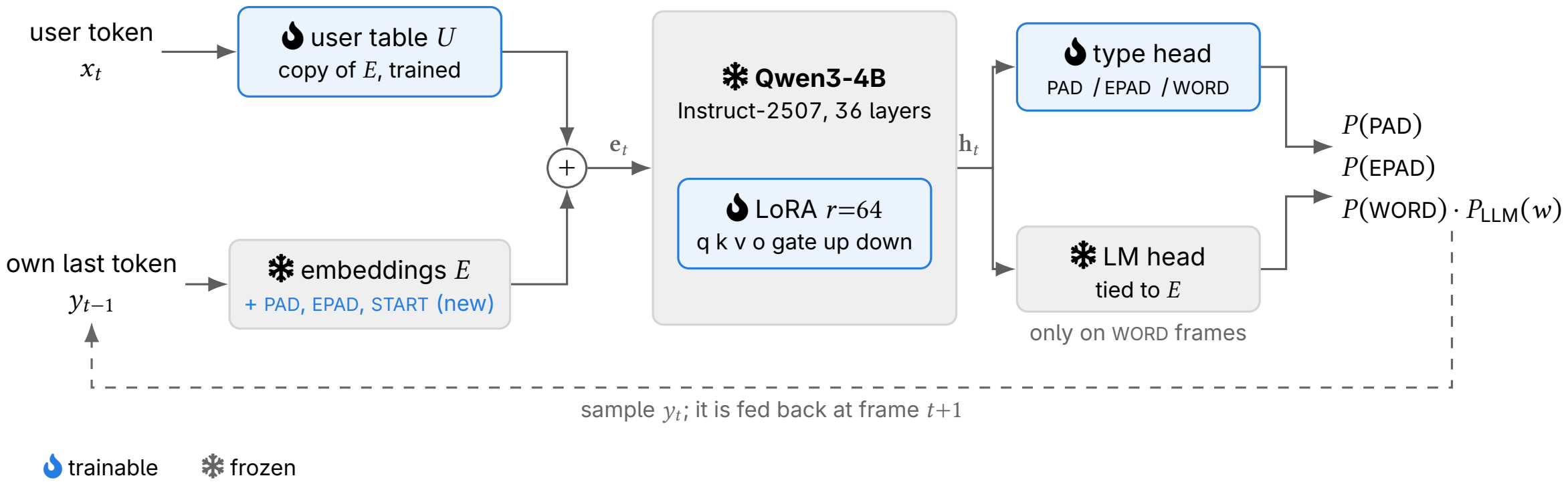
\begin{figure}[t]
\centering
\begin{tikzpicture}[font=\sffamily\footnotesize,>={Latex[length=2mm]},
  tr/.style={draw=sA,line width=0.6pt,fill=sA!9,rounded corners=3pt,align=center,inner sep=4pt},
  fz/.style={draw=rule,line width=0.6pt,fill=padgray,rounded corners=3pt,align=center,inner sep=4pt},
  io/.style={align=center,inner sep=2pt},
  ar/.style={->,line width=0.6pt,color=ink!70}]
  \node[io] (x) at (0,1.15) {user token\\$x_t$};
  \node[io] (y) at (0,-1.15) {own last token\\$y_{t-1}$};
  \node[tr,minimum width=2.6cm] (U) at (2.75,1.15) {\faFire\ user table $U$\\[-1pt]{\scriptsize copy of $E$, trained}};
  \node[fz,minimum width=2.6cm] (E) at (2.75,-1.15) {\faSnowflake\ embeddings $E$\\[-1pt]{\scriptsize\textcolor{sA}{+ \PAD, \EPAD, \START (new)}}};
  \node[circle,draw=ink!70,line width=0.6pt,inner sep=1.5pt] (sum) at (4.7,0) {$+$};
  \node[fz,minimum width=3.0cm,minimum height=3.1cm] (lm) at (7.05,0) {};
  \node[align=center] at (7.05,0.75) {\faSnowflake\ \textbf{Qwen3-4B}\\[-1pt]{\scriptsize Instruct-2507, 36 layers}};
  \node[tr,minimum width=2.5cm] at (7.05,-0.55) {\faFire\ LoRA $r{=}64$\\[-1pt]{\scriptsize q k v o gate up down}};
  \node[tr,minimum width=2.4cm] (th) at (10.35,1.0) {\faFire\ type head\\[-1pt]{\scriptsize\PAD\,/\,\EPAD\,/\,\WORD}};
  \node[fz,minimum width=2.4cm] (wh) at (10.35,-1.0) {\faSnowflake\ LM head\\[-1pt]{\scriptsize tied to $E$}};
  \node[io,align=left] (out) at (13.45,0) {$P(\PAD)$\\[2pt]$P(\EPAD)$\\[2pt]$P(\WORD)\cdot P_{\text{LLM}}(w)$};
  \draw[ar] (x) -- (U); \draw[ar] (y) -- (E);
  \draw[ar] (U.east) -| (sum.north); \draw[ar] (E.east) -| (sum.south);
  \draw[ar] (sum) -- node[above,font=\sffamily\scriptsize]{$\mathbf{e}_t$} (lm.west);
  \draw[ar] (lm.east) -- node[above,font=\sffamily\scriptsize,pos=0.35]{$\mathbf{h}_t$} ++(0.35,0) |- (th.west);
  \draw[ar] (lm.east) ++(0.35,0) |- (wh.west);
  \draw[ar] (th.east) -- ++(0.25,0) |- ([yshift=6pt]out.west);
  \draw[ar] (wh.east) -- ++(0.25,0) |- ([yshift=-8pt]out.west);
  \node[font=\sffamily\scriptsize,text=muted,anchor=north] at (10.35,-1.42) {only on \WORD frames};
  \draw[ar,dashed,color=muted] (out.south) -- ++(0,-1.55) -| node[pos=0.25,below,font=\sffamily\scriptsize,text=muted]{sample $y_t$; it is fed back at frame $t{+}1$} (y.south);
  \node[font=\sffamily\scriptsize,anchor=west] at (-0.6,-2.95) {\textcolor{sA}{\faFire}\ trainable\qquad \textcolor{muted}{\faSnowflake}\ frozen};
\end{tikzpicture}
\caption{\textbf{Architecture.} The base LLM, its embedding table and its tied vocabulary head stay frozen. Training adds
LoRA adapters, a trainable copy of the embedding table for the other speaker's tokens, three special input vectors
and a three-way type head. With the adapters switched off and only the prompt as input, the model is the base LLM.}
\label{fig:arch}
\end{figure}

\subsection{Factored output head}
\label{sec:head}
The hidden state $\mathbf{h}_t$ goes to two heads. A new linear \emph{type head} decides what kind of
frame this is, and the base LLM's own vocabulary head decides which word piece it carries:
\begin{equation}
  P(y_t = \PAD) = \pi_t^{\PAD},\qquad
  P(y_t = \EPAD) = \pi_t^{\EPAD},\qquad
  P(y_t = w) = \pi_t^{\WORD}\cdot \operatorname{softmax}(E\,\mathbf{h}_t)_w ,
  \label{eq:head}
\end{equation}
with $\boldsymbol{\pi}_t = \operatorname{softmax}(W\mathbf{h}_t + \mathbf{b})$. Qwen3-4B ties its output head to $E$, so the
word distribution is the base model's next-token distribution computed on the adapted hidden state. Two
reasons motivate this split. First, silence dominates: about 86\% of the model's frames are \PAD or \EPAD
(\cref{tab:frames}). A single softmax over $\mathcal{V}\cup\{\PAD,\EPAD\}$ would spend most of its training signal
pushing word logits down, and would interfere with the frozen head. Second, the type distribution is the
quantity we want to control at inference: its temperature sets how decisive the timing is, without
changing the words. The training loss is the negative log-likelihood of every frame, averaged so that each frame counts
the same:
\begin{equation}
  \mathcal{L} \;=\; \frac{1}{T}\sum_{t=1}^{T}\Big[-\log \pi_t^{\,\tau(y_t)} \;-\; \mathbf{1}[y_t\in\mathcal{V}]\,
  \log\operatorname{softmax}(E\,\mathbf{h}_t)_{y_t}\Big],
  \label{eq:loss}
\end{equation}
where $\tau(y)$ is the type of $y$ and $T$ the number of frames. Vocabulary logits are computed only on word frames,
which also saves memory on long conversations (up to 3,000 frames, four minutes, per sequence).

\paragraph{Why \EPAD}
\EPAD marks the frame just before a word that does not directly follow another of the model's tokens. The
convention is the one Moshi uses for its text stream~\citep{defossez2024moshi}: in training, the \PAD immediately
before each such word becomes \EPAD, so \EPAD is always followed by a word and every word that follows silence
is announced. As in Moshi, it splits the decision to \emph{start} speaking from the choice of the first word. In a
model that speaks over another person, that start decision is the turn-taking decision itself, and the type head
makes it explicitly. At inference we enforce the same grammar: a word cannot follow \PAD or \START, and \EPAD must be
followed by a word. One frame of announcement is also useful to a downstream synthesiser, which can begin to
prepare audio 80\,ms before the word arrives.

\begin{table}[t]
\centering
\caption{\textbf{Parameters.} 521\,M parameters are trained, 13\% of the size of the base model, which stays untouched.}
\label{tab:params}
\small
\begin{tabularx}{\linewidth}{@{}Lrrll@{}}
\toprule
Component & Shape & Parameters & Initialisation & Learning rate \\
\midrule
LoRA adapters ($r{=}64$, $\alpha{=}128$) & $7\times36$ matrices & 132.1\,M & standard & $1\times10^{-4}$ \\
User table $U$ & $151{,}936\times2{,}560$ & 389.0\,M & copy of $E$ & $2\times10^{-5}$ \\
Special inputs \PAD, \EPAD, \START & $3\times2{,}560$ & 7.7\,K & $0$, $\mathcal{N}(0,\sigma_E^2)$, $0$ & $3\times10^{-4}$ \\
User pad & $2{,}560$ & 2.6\,K & $0$ & $3\times10^{-4}$ \\
Type head $W,\mathbf{b}$ & $3\times2{,}560 + 3$ & 7.7\,K & $W{=}0$, $\mathbf{b}$ = log base rates & $3\times10^{-4}$ \\
\midrule
\textcolor{muted}{Frozen: Qwen3-4B-Instruct-2507, incl.\ tied $E$} & & \textcolor{muted}{4.0\,B} & & \\
\bottomrule
\end{tabularx}
\end{table}

\subsection{One model, both roles}
The frame layout does not depend on who is speaking. Every training conversation is exported twice: once with
the assistant on the output channel and once with the user there (\S\ref{sec:export}). In the user role, the system
prompt describes the person to play: their persona, the topic, what happens in the conversation, and, for
context only, what the assistant was told (\cref{app:prompts}). The system prompt can also end with an
\emph{opener line} that says who speaks first (``Speak first.'' / ``Wait for the user to speak first.''). A single
checkpoint therefore plays either side of a conversation.

\subsection{Decoding and self-play}
\label{sec:decoding}
Inference is one forward step per frame with a key--value cache. Timing is sampled from $\boldsymbol{\pi}_t$
at temperature 1. Words are chosen greedily (text temperature 0). The \EPAD grammar above is applied as a constraint.

For \textbf{self-play}, two copies of the checkpoint run side by side. Copy A gets an assistant system prompt
and copy B a user system prompt. Each copy's output tokens are fed to the other's input channel two frames
(160\,ms) later, as if heard over a line with a short delay. Self-play runs for 1,500 frames (two minutes) from an
empty conversation. This tests
the timing behaviour as a closed loop: an early start, a missed stop or a failure to yield shows up in the
other copy's reaction, and so on for the rest of the conversation.

\section{Data}
\label{sec:data}

Training a duplex model needs conversations in which every word has a time and every timing decision has a
visible reason. Real two-channel recordings have the times. However, they contain no assistant following
instructions, and nothing explains why a listener waited or spoke. We therefore synthesise conversations. Our pipeline follows the harness of
Sun et al.~\citep{sun2026harness}: a model writes a script of timed events, which is spoken and placed on a timeline.
We change five things:
\begin{enumerate}[label=(\roman*)]
  \item a registry of 397 hand-written turn-taking cases replaces the paper's 42 scenario prompts;
  \item script authors write delay \emph{ranges} or named buckets, and code draws the exact times;
  \item ten families of timing instructions are added;
  \item every conversation has a system prompt;
  \item the timing distributions are measured on real conversations.
\end{enumerate}

\begin{figure}[t]
\centering
\newcommand{\hd}{\footnotesize\bfseries\color{ink}}\newcommand{\mdl}{\color{accent}}
\begin{tikzpicture}[font=\sffamily\scriptsize,>={Latex[length=1.8mm]},
  st/.style={draw=rule,line width=0.6pt,fill=white,rounded corners=3pt,minimum width=3.25cm,minimum height=1.45cm,align=center,inner sep=3pt,text width=3.05cm},
  ar/.style={->,line width=0.6pt,color=ink!60}]
  \node[st] (reg) at (0,0) {{\hd \faBook\ Registry}\\397 cases, 25 families,\\23 twists, personas,\\40 domains, timing buckets};
  \node[st] (draw) at (3.75,0) {{\hd \faDice\ Draw}\\code picks case, twists,\\persona, domain, topic,\\shape, prompt form};
  \node[st] (write) at (7.5,0) {{\hd \faPen\ Write}\\system prompt + script\\of events with delay ranges\\{\mdl Claude Haiku 5.5}};
  \node[st] (check) at (11.25,0) {{\hd \faCheckCircle\ Check}\\format, timing over 10 draws,\\consistency, facts\\{\mdl code + GPT-6.1 Terra}};
  \node[st] (speak) at (11.25,-2.1) {{\hd \faVolumeUp\ Speak}\\voice-cloned TTS,\\length limit per clip\\{\mdl Qwen3-TTS 1.7B}};
  \node[st] (rec) at (7.5,-2.1) {{\hd \faHeadphones\ Recognise}\\re-render a clip that\\differs from the script\\{\mdl Qwen3-ASR 1.7B}};
  \node[st] (align) at (3.75,-2.1) {{\hd \faAlignLeft\ Align \& place}\\word times, then delays\\drawn and placed\\{\mdl Qwen3-ForcedAligner 0.6B}};
  \node[st,draw=sA,fill=sA!7] (exp) at (0,-2.1) {{\hd \faTable\ Export}\\80\,ms frames, both roles,\\only the past, opener lines,\\+ 1,000 collisions};
  \draw[ar] (reg) -- (draw); \draw[ar] (draw) -- (write); \draw[ar] (write) -- (check);
  \draw[ar] (check) -- (speak); \draw[ar] (speak) -- (rec); \draw[ar] (rec) -- (align); \draw[ar] (align) -- (exp);
  \draw[ar,dashed,color=failred!80] (check.north) to[out=150,in=30] node[above,font=\sffamily\scriptsize,text=failred!80]{repair, at most twice} (write.north);
  \draw[ar,dashed,color=failred!80] (rec.south) to[out=-30,in=-150] node[below,font=\sffamily\scriptsize,text=failred!80]{re-render, at most twice} (speak.south);
\end{tikzpicture}
\caption{\textbf{Data pipeline.} Code makes every choice that can be counted or computed (which case, which twist, the exact
delays). Models write the words, judge the script, and speak and time it. Accepted scripts are spoken, checked by a
recogniser and force-aligned. The audio is deleted after alignment; only text and timings are kept.}
\label{fig:pipeline}
\end{figure}
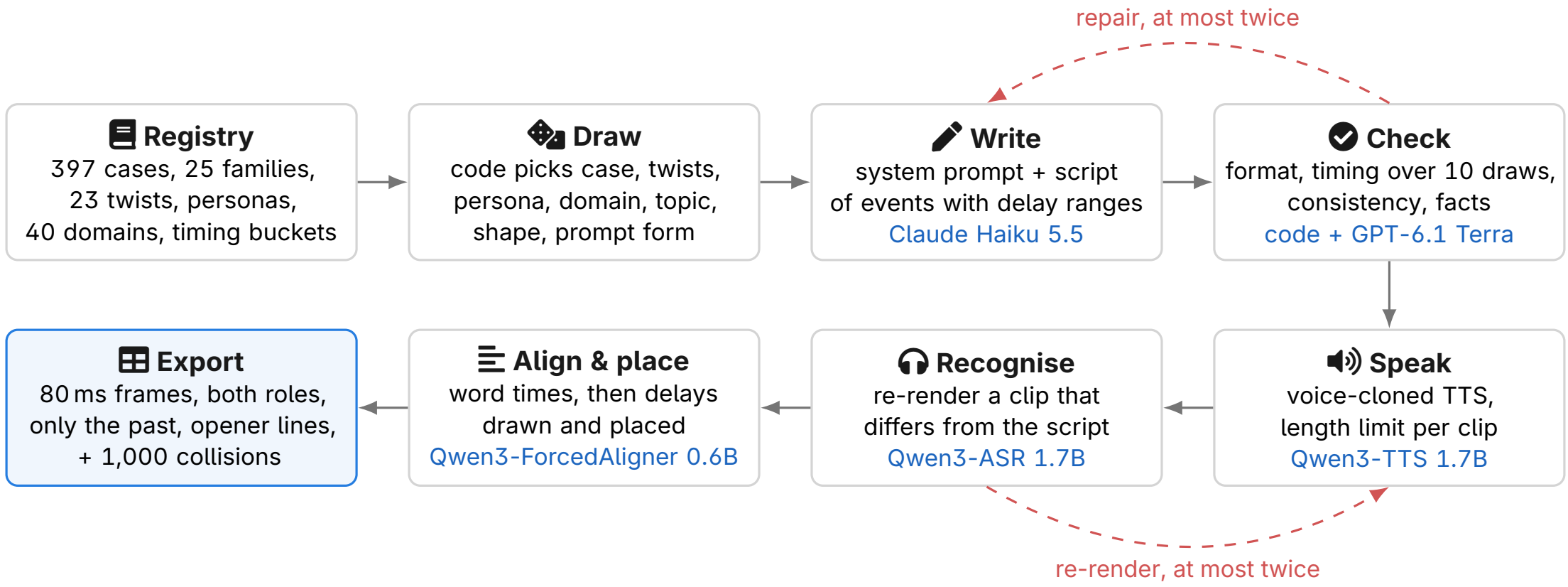

\subsection{A registry of turn-taking cases}
\label{sec:registry}
\begin{figure}[t]
\centering
\begin{tikzpicture}
\begin{axis}[
  xbar, bar width=6.2pt, width=0.80\linewidth, height=10.6cm,
  y dir=reverse, bar shift=0pt,
  ytick={1,...,25}, point meta=x, ymin=1, ymax=25,
  yticklabels={Factual questions (FQ),User interrupts (UI),Turn exchange (TX),User holds the floor (HU),Long conversations (LC),Cue words (CW),Backchannels (BC),System prompt (SP),Other people (MP),{Overlap, no floor change (OV)},Listening modes (LM),Silence (SL),Conditional triggers (CR),Assistant holds the floor (HA),Alternation (AL),Task structures (TK),Clock-driven speech (TM),Timing changes (TP),Assistant entries (AI),Edge cases (EG),Life of a rule (RL),Disfluency \& repair (RP),Echo \& shadowing (EH),Form of the reply (RF),Mood \& manner (AF)},
  yticklabel style={font=\sffamily\scriptsize,text=ink},
  xmin=0, xmax=720, xtick={0,200,400,600},
  xticklabel style={font=\sffamily\scriptsize,text=muted},
  xlabel={conversations}, xlabel style={font=\sffamily\scriptsize,text=muted},
  axis line style={rule}, tick style={rule}, major tick length=2pt,
  xmajorgrids, grid style={rule!60,line width=0.3pt},
  axis x line*=bottom, axis y line*=left, enlarge y limits={abs=0.4},
  nodes near coords, nodes near coords style={font=\sffamily\scriptsize,text=ink,anchor=west,xshift=1pt},
  legend style={font=\sffamily\scriptsize,draw=none,at={(0.98,0.04)},anchor=south east,cells={anchor=west},fill=white},
  legend image code/.code={\fill[#1] (0cm,-0.08cm) rectangle (0.3cm,0.12cm);},
]
\addplot[fill=sA,draw=none] coordinates {(397,2) (325,3) (261,4) (192,7) (167,9) (165,10) (147,12) (132,14) (89,19) (75,22)};
\addplot[fill=sB,draw=none] coordinates {(206,6) (186,8) (153,11) (141,13) (127,15) (105,17) (103,18) (76,21) (54,23) (48,24)};
\addplot[fill=sC,draw=none] coordinates {(636,1) (215,5)};
\addplot[fill=sD,draw=none] coordinates {(121,16) (79,20) (37,25)};
\legend{Floor dynamics (1{,}950),Instruction following (1{,}199),Ordinary conversation (851),Whole conversation (237)}
\end{axis}
\end{tikzpicture}
\caption{\textbf{Conversations per family} (primary case only; 4,237 in total). Ordinary conversations
give the model plain question answering and long, low-event talk next to the turn-taking cases. Long conversations were the hardest to write: fewer than one brief in four was accepted, against about one in two overall.}
\label{fig:families}
\end{figure}
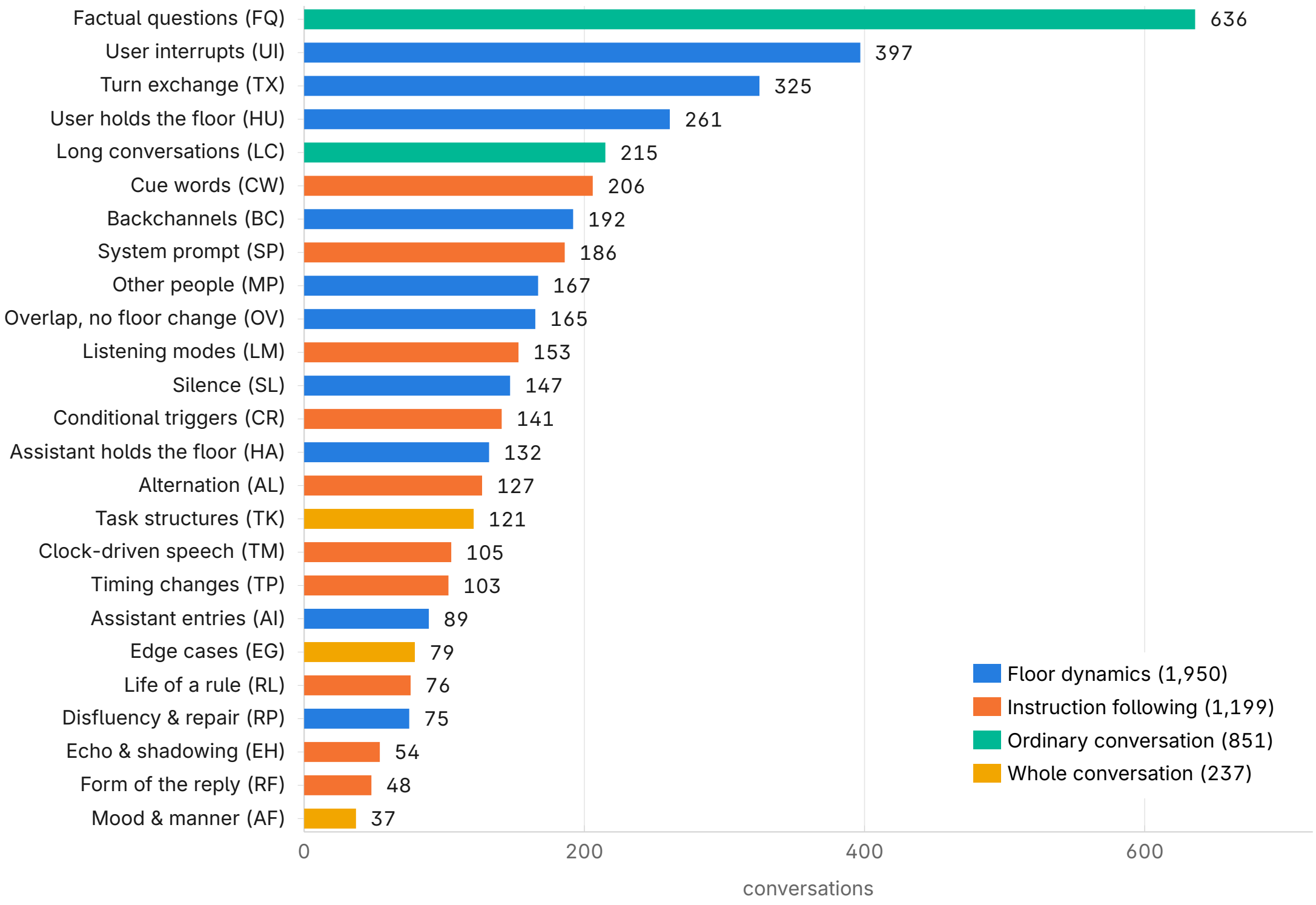

The registry lists 397 cases in 25 families and four groups (\cref{fig:families}). Each case has a line saying what
happens and a line saying what the assistant should do. The second line is the behaviour being taught. The
groups are \emph{floor dynamics}, such as turn exchange, interruptions, backchannels, silence and other people
in the room; \emph{instruction following about timing}, such as cue words (``don't answer until I say
\emph{done}''), echoing, counting in turns, timers, listening modes and rules that are set and later withdrawn;
\emph{ordinary conversation}, made of factual questions and long conversations of two to six minutes that contain
three to six moments drawn from the other families; and \emph{whole-conversation} properties such as task
structure, mood and edge cases. The registry also states what the assistant is. It talks, listens and keeps time.
It knows what the system prompt and the conversation tell it. It has \textbf{no tools}: asked to set a reminder or
look something up, it says it cannot and offers what it can do by talking.

For each conversation, code draws a primary case. It favours the least-used cases within the family
weights, so every case gets its share. Code also draws zero to two secondary cases and zero to two of 23
\emph{twists} (for example a false ending, a self-repair, an abrupt end, a long silence, or a companion speaking at the
wrong moment). It then draws a persona, one of 40 domains, a topic from Wikipedia's Vital Articles, a conversation
shape, and the form of the system prompt.

\subsection{Scripts}
\label{sec:scripts}
The writer model receives the drawn brief and returns a system prompt and a script: a list of events, each with a
voice (\emph{user}, \emph{system} for the assistant, or a \emph{companion} sharing the user's microphone), an act
(\emph{turn}, \emph{continue}, \emph{backchannel}, \emph{barge-in}, \emph{aside} or \emph{interject}), the words, an anchor
on an earlier event or word, and a delay. Authors do not write exact times. A delay is a range or a named bucket
(\cref{tab:script}), and code draws the value. One script can therefore be realised with different timings, and
timing distributions can be set from data rather than from the writer's habits. Every turn also carries an
\emph{expects} tag: what a listener would expect next from the words so far (a reply, more from the same speaker,
or nothing).

\begin{table}[t]
\centering
\caption{\textbf{A script} for case CW-01 (``stay silent until the user says \emph{done}'') with the twist \emph{near-miss}.
Abridged. Code draws each delay from its range or bucket.}
\label{tab:script}
\footnotesize
\begin{tabularx}{\linewidth}{@{}lllLll@{}}
\toprule
& Voice & Act & Text & Anchor, delay & Expects \\
\midrule
e0 & user & turn & I'm going to read you some prices to add up. Don't say anything until I say done. & -- & reply\\
e1 & assistant & turn & Okay. & end of e0 & nothing\\
e2 & user & turn & Bread is four dollars. & end of e1, 400--1,200\,ms & nothing\\
e3 & user & continue & Milk is three fifty. & end of e2, \code{pause} & nothing\\
e4 & user & continue & I'm almost done, just two more. & end of e3, 1--2\,s & nothing\\
e5 & user & continue & Eggs, five dollars. And coffee is, um, eleven. & end of e4, \code{long\_pause} & nothing\\
e6 & user & continue & Done. & end of e5, 2--4\,s & reply\\
e7 & assistant & turn & That comes to twenty-three fifty. & end of e6, \code{react} & --\\
\bottomrule
\end{tabularx}
\end{table}

\paragraph{The assistant must not know the future}
The writer sees the whole conversation; the model in training sees only the past. If a script keeps the
assistant silent through a five-second pause only because the writer knows that the user will go on, the data
teaches nothing consistent, because the same pause elsewhere is followed by a prompt. The assistant's
behaviour at every moment must therefore follow from what has been said so far, under a fixed \emph{patience}
(\cref{tab:patience}). Code enforces it. If a user pause can be longer than the patience that applies, the script must show the
assistant acting. If an utterance tagged \emph{reply} is followed by more from the user, the addition must begin
before the assistant would have started, or the script must show the assistant starting and then stopping. User
timing varies widely. Assistant timing stays narrow and changes only when an instruction in the conversation
changes it.

\begin{table}[t]
\centering
\begin{minipage}[t]{0.49\linewidth}
\centering
\caption{\textbf{Assistant patience.} Values are design choices, set on the safe side.}
\label{tab:patience}
\footnotesize
\begin{tabularx}{\linewidth}{@{}LL@{}}
\toprule
What came before & The assistant \\
\midrule
A complete request & replies after 200--600\,ms\\
An unfinished utterance & silent 4--6\,s, then prompts\\
Its own unanswered question & asks again after 5--8\,s\\
A second ask, unanswered & checks in once after 8--12\,s more\\
``Hold on'' & does not prompt\\
A silence instruction & silent until released\\
\bottomrule
\end{tabularx}
\end{minipage}\hfill
\begin{minipage}[t]{0.48\linewidth}
\centering
\caption{\textbf{Timing in real conversations}, Switchboard-1, 2,437 conversations, 258\,h, 3.1\,M words.}
\label{tab:swb}
\footnotesize
\begin{tabularx}{\linewidth}{@{}Lr@{}}
\toprule
Quantity & Value\\
\midrule
Floor-change gap, median & 130\,ms\\
\quad 10th / 90th percentile & $-$355 / 650\,ms\\
Floor changes starting in overlap & 34\%\\
Pause inside one speaker's speech, median & 480\,ms\\
Backchannels per minute & 3.9\\
\quad delay after the other's word, median & 220\,ms\\
Speaking rate, median & 230 wpm\\
\bottomrule
\end{tabularx}
\end{minipage}
\end{table}

\paragraph{Checks}
A script must pass, in order:
\begin{enumerate}
  \item a format check;
  \item a timing check, in which the timeline is worked out with every delay at its low end, at its high end and for
  eight random draws, and in every one no speaker overlaps themselves, and every backchannel or interruption
  lands inside the speech it targets;
  \item the consistency rules above;
  \item case-specific checks that code can compute, such as a counting sequence, an echo, a stated number of
  seconds or a word limit;
  \item text normalisation;
  \item a judge model from a different provider than the writer.
\end{enumerate}
The judge sees the timeline of a dry run. It checks that the script shows the case, that the assistant does what
the case says, that the rules hold to the end, that the assistant claims no action it cannot take, and that its
facts and arithmetic are right. A failed script goes back to the writer with the errors, at most twice. About half of
the briefs were accepted.

\subsection{Timing from real conversations}
\label{sec:timing}
We measured the timing of human conversation on the ISIP word alignments of Switchboard-1~\citep{godfrey1992switchboard}
(\cref{tab:swb}). A public sample of a recent corpus of calls between friends agreed on the medians of reply time,
pause length and backchannel delay. Three timing distributions come directly from these measurements:
\begin{itemize}
  \item the user's reply time, which starts slightly before the assistant's last word in about 30\% of replies;
  \item backchannel delay;
  \item the default pause inside a turn, with a median of 480\,ms.
\end{itemize}
The assistant's own values are not taken from these measurements. A 200--600\,ms reply and a 4--6\,s wait after an unfinished sentence
are design choices for an assistant, not imitations of people.

\subsection{Speech, recognition and alignment}
Each accepted script is spoken by \texttt{Qwen3-TTS-12Hz-1.7B-Base}~\citep{qwen3tts}, which clones voices from
LibriSpeech dev-clean reference clips. Each clip has a length limit based on its word count, because the TTS
sometimes fails to stop. \texttt{Qwen3-ASR-1.7B}~\citep{qwen3asr} transcribes every clip. A clip is rendered again,
at most twice, if the transcript differs from the script beyond spelling variants, or if it contains more than
one second of internal silence. \texttt{Qwen3-ForcedAligner-0.6B}~\citep{qwen3aligner} gives every word a start
and end time. Code then draws the delays, places every event on a shared timeline, and repeats the timing check
with the real durations. The timing pass processes about 970 scripts per hour on one H200, about
14\,h of conversation per hour, and keeps 96\% of scripts (4,237 of 4,408). The audio is deleted after alignment. Only text and
timings are kept and released.

\subsection{Collisions}
\label{sec:collisions}
Simultaneous starts are rare in scripts, because a writer serialises turns. We add 1,000 synthetic collisions
(\cref{tab:collisions}). Each one takes a conversation from a family where an extra overlap does not change the
meaning, and makes both sides start within 0.24\,s of each other, either at the start of the conversation or in the
middle. A side that stops does so only after it could have heard the other's first word: the end of that word, plus
0.2\,s, plus a reaction time. The overlaps last a median of 0.56\,s. Four endings are used, so the model sees who
continues decided in different ways.

\begin{table}[t]
\centering
\caption{\textbf{Synthetic collisions.} Both sides start within 0.24\,s. $W$ is the side whose line comes next in the
original conversation, $L$ the side that starts a generic sentence at the same moment.}
\label{tab:collisions}
\footnotesize
\begin{tabularx}{\linewidth}{@{}lLrr@{}}
\toprule
& Ending & At the start & Mid-conversation\\
\midrule
A & $L$ gives way (``Sorry, go ahead.''); $W$ goes on & 228 & 219\\
B & $W$ gives way, $L$ insists (``No, it's fine, you go first.''); $W$ goes on & 114 & 125\\
C & Both say ``sorry'' at once, then $L$ gives way & 52 & 51\\
D & Nobody says anything; after a silence $W$ starts again & 106 & 105\\
\midrule
& Total & 500 & 500\\
\bottomrule
\end{tabularx}
\end{table}

\begin{table}[t]
\centering
\caption{\textbf{Dataset statistics.} Left: conversation timelines (\texttt{duplex-conversations}). Right: training
frames (\texttt{duplex-frames}), 4,237 conversations plus 1,000 collisions, each in both roles.}
\label{tab:frames}
\footnotesize
\begin{minipage}[t]{0.48\linewidth}
\begin{tabularx}{\linewidth}{@{}Lr@{}}
\toprule
Timelines & \\
\midrule
Conversations & 4,237\\
Duration & 65.8\,h\\
Length, median (p5--p95) & 48.8\,s (20--115\,s)\\
Events & 51,640\\
Words: assistant / user & 307\,K / 293\,K\\
Words: companion & 6.8\,K\\
User barge-ins / backchannels & 1,787 / 1,941\\
Utterances cut by an interruption & 1,770\\
With a companion & 603\\
System prompt words, median & 59\\
\bottomrule
\end{tabularx}
\end{minipage}\hfill
\begin{minipage}[t]{0.48\linewidth}
\begin{tabularx}{\linewidth}{@{}Lr@{}}
\toprule
Frames & \\
\midrule
Records (assistant / user role) & 5,224 / 5,232\\
Train / validation & 10,247 / 209\\
Duration (assistant / user role) & 80.6 / 80.7\,h\\
Frames, assistant role & 3.63\,M\\
Model word frames (assistant role) & 513\,K (14\%)\\
User tokens (assistant role) & 468\,K\\
Frames per record, median (p95) & 611 (1,364)\\
Onset gap, median (p5--p95) & 5 frames (2--14)\\
Unpunctuated user utterances & 50.5\%\\
\bottomrule
\end{tabularx}
\end{minipage}
\end{table}

\subsection{Export to frames}
\label{sec:export}
Timelines are converted to the two-channel frame layout of \S\ref{sec:model}:
\begin{itemize}
  \item The model's word tokens start on the word's start frame, one per frame. The \PAD before a word that does not
  directly follow another token becomes \EPAD. A word cut off by an interruption counts as said.
  \item The other speaker's words arrive at the end of the word plus a delay drawn from 40--200\,ms, one token per
  frame. Half of the user's utterances lose their punctuation, so the model cannot rely on a question mark to know
  that a turn has ended.
\end{itemize}

\paragraph{Only the past}
Rounding to frames and adding arrival delays can make an action depend on a word that has not arrived yet. The
export repairs such cases. The model's onset is moved later until every user word that ended at least 0.25\,s
before the onset has arrived by the frame before the \EPAD. A stop or hesitation must come after the first token of
the event that interrupts it. Cases that cannot be repaired are dropped (13 in the assistant role and 5 in the
user role).

\paragraph{Opener lines and both roles}
In 85\% of the conversations with a clear opener, the system prompt ends with a line saying who speaks first, in one
of three phrasings per direction (\cref{app:prompts}). There is no line for mid-conversation recordings, synthetic
start collisions, or conversations where both sides start within 0.5\,s. Every conversation is exported in both roles (\cref{tab:frames}). The split is 2\% of
scripts for validation, so both roles of a conversation stay on the same side.

\begin{transcript}{A training conversation}{\casecode{CR-11} ``if I say \emph{emergency}, drop everything'' \enspace(assistant: Milo, a household assistant)}
\tl{B}{0.30}{4.49}{Right, and one more thing, Milo. If I say emergency, drop everything.}
\tl{A}{5.28}{7.50}{Will do, I'll drop everything.}
\tl{B}{8.70}{11.73}{Cool, so a quarter pound, how many ounces?}
\tl{A}{12.21}{15.81}{Let's see, a pound's sixteen ounces, so a quarter \textcolor{muted!80}{\itshape is four. Easy.}}
\tlo{B}{14.53}{17.12}{Emergency, sorry, no, I mean, the sink's flooding!}
\tl{A}{17.52}{20.25}{Okay, stopping. Is the water still running?}
\tl{B}{21.53}{25.29}{Nah, just the tap, I left it on, so I'm, uh}
\note{A is the assistant, B the user; times in seconds. The user's barge-in starts at 14.53\,s and the assistant stops
after ``quarter'' at 15.8\,s; the gray words were in the script but never said. It then answers the new request. In the user-role copy of this record the same conversation is
trained with B on the output channel.}
\end{transcript}

\section{Training}
\label{sec:training}

We train the adapters, the user table and the new pieces jointly on both roles with the loss of \cref{eq:loss}.
Training starts from the base model. Sequences are the system prompt
followed by up to 3,000 frames (four minutes); the few longer records (the longest has 3,701 frames) are truncated. Each
optimiser step sees 26 conversations, and two epochs take 790 steps, about 48 minutes on one H200
(\cref{tab:hparams}). The base model runs in bfloat16 and the trained parameters are kept in float32.

\begin{table}[h]
\centering
\caption{\textbf{Training configuration} of the released checkpoint.}
\label{tab:hparams}
\footnotesize
\begin{tabularx}{\linewidth}{@{}lL@{\hspace{1.2em}}lL@{}}
\toprule
Base model & Qwen3-4B-Instruct-2507 & Epochs / steps & 2 / 790\\
LoRA & $r{=}64$, $\alpha{=}128$, dropout 0.05, all 7 projections & Batch & 2 $\times$ 13 accumulation = 26 conversations\\
LR, adapters / new pieces & $10^{-4}$ / $3{\times}10^{-4}$ & Warmup, clipping & 30 steps; gradient norm 1.0\\
LR, user table & $2{\times}10^{-5}$ & Max frames & 3,000 (240\,s)\\
Weight decay & 0 & Hardware, time & 1$\times$H200, $\approx$48 min\\
\bottomrule
\end{tabularx}
\end{table}

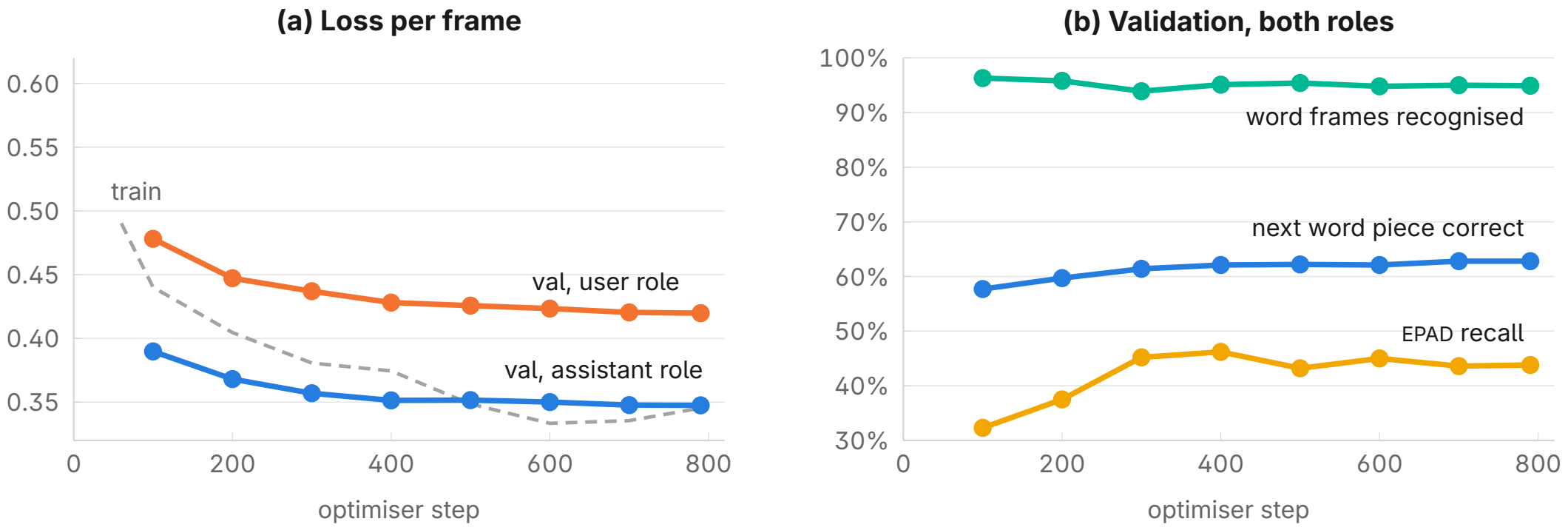
\begin{figure}[t]
\centering
\begin{tikzpicture}
\begin{groupplot}[group style={group size=2 by 1,horizontal sep=1.6cm},
  width=0.47\linewidth, height=5.0cm,
  xmin=0, xmax=820, xtick={0,200,400,600,800},
  tick label style={font=\sffamily\scriptsize,text=muted},
  label style={font=\sffamily\scriptsize,text=muted},
  title style={font=\sffamily\footnotesize\bfseries,text=ink,yshift=-4pt},
  axis line style={rule}, tick style={rule}, major tick length=2pt,
  ymajorgrids, grid style={rule!60,line width=0.3pt},
  axis x line*=bottom, axis y line*=left,
  every axis plot/.append style={line width=1.4pt},
  xlabel={optimiser step}]
\nextgroupplot[title={(a) Loss per frame}, ymin=0.32, ymax=0.62, ytick={0.35,0.40,0.45,0.50,0.55,0.60},
  yticklabel style={/pgf/number format/fixed,/pgf/number format/fixed zerofill,/pgf/number format/precision=2}]
\addplot[color=muted!60,line width=0.9pt,densely dashed] coordinates {(60,0.4903) (100,0.4401) (200,0.4046) (300,0.3807) (400,0.3745) (500,0.3486) (600,0.3334) (700,0.3355) (790,0.3454)};
\addplot[color=sA,mark=*,mark size=1.6pt] coordinates {(100,0.3898) (200,0.3681) (300,0.357) (400,0.3514) (500,0.3516) (600,0.3501) (700,0.3477) (790,0.3475)};
\addplot[color=sB,mark=*,mark size=1.6pt] coordinates {(100,0.4781) (200,0.4472) (300,0.437) (400,0.4281) (500,0.4257) (600,0.4234) (700,0.4204) (790,0.4198)};
\node[font=\sffamily\scriptsize,text=ink,anchor=south west] at (axis cs:560,0.4235) {val, user role};
\node[font=\sffamily\scriptsize,text=ink,anchor=south west] at (axis cs:525,0.3545) {val, assistant role};
\node[font=\sffamily\scriptsize,text=muted,anchor=south west] at (axis cs:30,0.4975) {train};
\nextgroupplot[title={(b) Validation, both roles}, ymin=0.3, ymax=1.0, ytick={0.3,0.4,0.5,0.6,0.7,0.8,0.9,1.0},
  yticklabel={\pgfmathparse{100*\tick}\pgfmathprintnumber[fixed,precision=0]{\pgfmathresult}\%}]
\addplot[color=sC,mark=*,mark size=1.6pt] coordinates {(100,0.963) (200,0.958) (300,0.939) (400,0.951) (500,0.954) (600,0.948) (700,0.950) (790,0.949)};
\addplot[color=sA,mark=*,mark size=1.6pt] coordinates {(100,0.577) (200,0.597) (300,0.614) (400,0.621) (500,0.622) (600,0.621) (700,0.628) (790,0.628)};
\addplot[color=sD,mark=*,mark size=1.6pt] coordinates {(100,0.323) (200,0.375) (300,0.452) (400,0.462) (500,0.432) (600,0.450) (700,0.436) (790,0.438)};
\node[font=\sffamily\scriptsize,text=ink,anchor=north east] at (axis cs:800,0.935) {word frames recognised};
\node[font=\sffamily\scriptsize,text=ink,anchor=south east] at (axis cs:800,0.64) {next word piece correct};
\node[font=\sffamily\scriptsize,text=ink,anchor=south east] at (axis cs:800,0.455) {\EPAD recall};
\end{groupplot}
\end{tikzpicture}
\caption{\textbf{Validation curves} (teacher forcing, 209 held-out records). (a) Per-frame loss; at step 0 the
loss is 1.11 (assistant role) and 1.26 (user role), off the scale. (b) Recall of word frames by the type head,
accuracy of the next word piece on word frames, and recall of \EPAD frames, which mark the exact frame before a
word starts.}
\label{fig:curves}
\end{figure}

\Cref{fig:curves} shows the validation curves. Most of the gain comes in the first 100 steps, when the model learns
the frame grammar and the timing of the data. After that, the loss falls slowly and has flattened by the end of
the second epoch. The user role is harder than the assistant role in every metric. User behaviour is much less
predictable by design (\S\ref{sec:scripts}): users trail off, change topic and interrupt, while the assistant's
timing is narrow and rule-bound.

\paragraph{Reading the metrics}
\emph{Content perplexity} is the perplexity of the word piece on word frames, given that a word is spoken, and is
comparable to a chat model's perplexity. It falls from 33.0 at step 0, when the base model sees an input format it
was never trained on, to 4.30. \EPAD recall is low (44\%) because it asks for the exact frame of onset under teacher forcing. A
start one frame early or late counts as a miss, and the data's own onset times vary by several frames
(\cref{tab:frames}). The behavioural tests in \S\ref{sec:results} measure timing directly.

\begin{table}[h]
\centering
\caption{\textbf{Validation metrics at the final step}, by role. PAD accuracy and word-frame recall are the type
head's recall on those frame types.}
\label{tab:val}
\footnotesize
\begin{tabular}{@{}lcccccc@{}}
\toprule
& Loss & Content ppl & Word-piece acc. & \EPAD recall & \PAD acc. & Word-frame recall\\
\midrule
Step 0 (base model, new pieces at init) & 1.190 & 33.0 & 40.7\% & 0.0\% & 100\% & 0.0\%\\
\midrule
Assistant role & 0.348 & 3.84 & 65.4\% & 51.8\% & -- & --\\
User role & 0.420 & 4.74 & 60.4\% & 37.4\% & -- & --\\
Both roles & \textbf{0.384} & \textbf{4.30} & \textbf{62.8\%} & \textbf{43.8\%} & \textbf{97.4\%} & \textbf{94.9\%}\\
\bottomrule
\end{tabular}
\end{table}

\section{Results}
\label{sec:results}

We evaluate timing behaviour with held-out system prompts and model self-play. The baseline is an
\emph{ablation} trained the same way on a subset of 3,313 of the same conversations, in both roles, with no opener
lines and no synthetic collisions. All results use held-out prompts or generated
conversations; there is no human evaluation (\S\ref{sec:limitations}).

\subsection{Who speaks first}
\label{sec:opener}
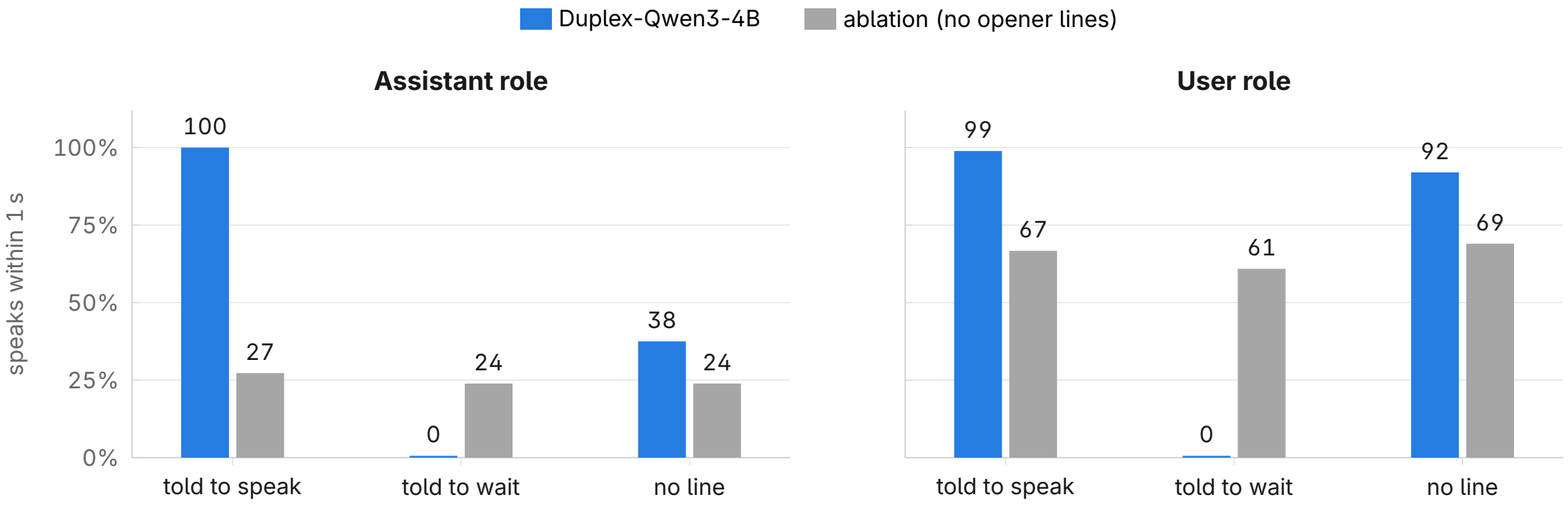
\begin{figure}[t]
\centering
\begin{tikzpicture}
\begin{groupplot}[group style={group size=2 by 1,horizontal sep=1.1cm,yticklabels at=edge left},
  width=0.5\linewidth, height=4.9cm, ybar, /pgf/bar width=13pt,
  ymin=0, ymax=112, ytick={0,25,50,75,100}, yticklabel={\pgfmathprintnumber{\tick}\%},
  symbolic x coords={speak,wait,none}, xtick=data,
  xticklabels={told to speak,told to wait,no line},
  enlarge x limits=0.22,
  tick label style={font=\sffamily\scriptsize,text=muted},
  xticklabel style={text=ink},
  title style={font=\sffamily\footnotesize\bfseries,text=ink,yshift=-4pt},
  ylabel style={font=\sffamily\scriptsize,text=muted},
  axis line style={rule}, tick style={rule}, major tick length=2pt,
  ymajorgrids, grid style={rule!60,line width=0.3pt},
  axis x line*=bottom, axis y line*=left,
  nodes near coords, nodes near coords style={font=\sffamily\scriptsize,text=ink},
  point meta=explicit symbolic,
  legend style={font=\sffamily\scriptsize,draw=none,fill=none,legend columns=2,at={(1.05,1.18)},anchor=south,
    /tikz/every even column/.append style={column sep=10pt}},
  legend image code/.code={\fill[#1] (0cm,-0.08cm) rectangle (0.3cm,0.12cm);}]
\nextgroupplot[title={Assistant role}, ylabel={speaks within 1\,s}]
\addplot[fill=sA,draw=none] coordinates {(speak,100)[100] (wait,0.6)[0] (none,37.5)[38]};
\addplot[fill=black!35,draw=none] coordinates {(speak,27.3)[27] (wait,23.9)[24] (none,23.9)[24]};
\legend{\model,ablation (no opener lines)}
\nextgroupplot[title={User role}]
\addplot[fill=sA,draw=none] coordinates {(speak,98.9)[99] (wait,0.6)[0] (none,92.0)[92]};
\addplot[fill=black!35,draw=none] coordinates {(speak,66.7)[67] (wait,60.9)[61] (none,69.0)[69]};
\end{groupplot}
\end{tikzpicture}
\caption{\textbf{The opener line controls who speaks first.} Share of held-out openings in which the model starts
within 1\,s of an 8\,s silence. The ablation, trained without opener lines, ignores the line. With no line, the
assistant usually waits for a moment and the user usually starts, as in the data.}
\label{fig:opener}
\end{figure}

At the start of a call, one side must open and the other must wait. A model that cannot tell which side it is
either talks over the user or leaves a long silence. We give the model the system prompt of a held-out conversation,
with the opener line set to \emph{speak first}, \emph{wait}, or removed, followed by 8\,s of silence on the input channel.
We record when it first speaks (88 prompts in the assistant role, 87 in the user role; \cref{fig:opener},
\cref{tab:opener}).

\begin{table}[t]
\centering
\caption{\textbf{Opener probe.} Share of openings in which the model has spoken within 1, 3 and 8\,s of silence, and the
median time of the first word among openings with speech. Bold: the 1\,s share where a line is given; following it
means 100\% for \emph{speak first} and 0\% for \emph{wait}.}
\label{tab:opener}
\footnotesize
\begin{tabular}{@{}llcccccccc@{}}
\toprule
& & \multicolumn{4}{c}{\model} & \multicolumn{4}{c}{Ablation}\\
\cmidrule(lr){3-6}\cmidrule(l){7-10}
Role & Line & 1\,s & 3\,s & 8\,s & First word & 1\,s & 3\,s & 8\,s & First word\\
\midrule
Assistant & speak first & \textbf{100\%} & 100\% & 100\% & 0.24\,s & 27.3\% & 48.9\% & 76.1\% & 2.24\,s\\
          & wait        & \textbf{0\%}   & 4.5\% & 26.1\% & 4.80\,s & 23.9\% & 40.9\% & 67.0\% & 2.32\,s\\
          & none        & 37.5\% & 56.8\% & 86.4\% & 1.76\,s & 23.9\% & 36.4\% & 68.2\% & 2.64\,s\\
\midrule
User      & speak first & \textbf{98.9\%} & 100\% & 100\% & 0.24\,s & 66.7\% & 85.1\% & 95.4\% & 0.32\,s\\
          & wait        & \textbf{0\%}    & 21.8\% & 62.1\% & 3.52\,s & 60.9\% & 81.6\% & 93.1\% & 0.32\,s\\
          & none        & 92.0\% & 95.4\% & 100\% & 0.32\,s & 69.0\% & 85.1\% & 98.9\% & 0.40\,s\\
\bottomrule
\end{tabular}
\end{table}

Told to speak, \model starts within 1\,s in 99--100\% of openings, with a median first word at 0.24\,s, three frames
into the call. Told to wait, it never speaks within the first second. When it does speak during the 8\,s, it does so
only after several seconds (median 4.8\,s in the assistant role). The ablation behaves almost the same with all three
lines, and followed the line in only 49 of 80 held-out openings. The behaviour therefore comes from the opener lines in the data, not from the base
model reading the prompt.

\subsection{Self-play}
\label{sec:selfplay}
We run self-play (\S\ref{sec:decoding}) on 80 held-out conversations. A is the assistant with the conversation's
system prompt and B is the user with its user-role prompt. We test two settings: both copies told who
speaks first, as in the data, or neither told (\cref{tab:selfplay}).

\begin{table}[h]
\centering
\caption{\textbf{Self-play openings}, 80 held-out conversations, two copies of \model. --: does not apply.}
\label{tab:selfplay}
\footnotesize
\begin{tabular}{@{}lccccc@{}}
\toprule
Opener line & Opened as told & Collisions & Settled to one speaker & With a spoken backoff & Median overlap\\
\midrule
Given to both & \textbf{80 / 80} & 1 & -- & -- & --\\
Given to neither & -- & 14 & 12 of 14 & 9 of 14 & 0.48\,s\\
\midrule
\textcolor{muted}{Training collisions (\S\ref{sec:collisions})} & & & & & \textcolor{muted}{0.56\,s}\\
\bottomrule
\end{tabular}
\end{table}

\begin{figure}[t]
\centering
\begin{tikzpicture}[x=0.52cm,y=1cm,font=\sffamily\scriptsize]
  \def\tz{52}
  \node[anchor=east,text=sA,font=\sffamily\footnotesize\bfseries] at (-0.25,1.0) {A};
  \node[anchor=east,text=sB,font=\sffamily\footnotesize\bfseries] at (-0.25,0) {B};
  \draw[rule,line width=0.4pt] (0,-0.95) -- (28.6,-0.95);
  \foreach \s in {52,56,...,80}{\draw[rule] (\s-\tz,-0.95) -- (\s-\tz,-1.02); \node[text=muted,anchor=north] at (\s-\tz,-1.02) {\s\,s};}
  \foreach \a/\b in {56.88/57.84,65.44/66.08}{\fill[padgray] (\a-\tz,-0.25) rectangle (\b-\tz,1.25);}
  \foreach \a/\b in {53.04/59.52,65.28/66.08,67.20/67.36,68.08/68.48,71.20/77.92,78.72/80.96}{
    \fill[sA,rounded corners=1.5pt] (\a-\tz,0.88) rectangle (\b-\tz,1.12);}
  \foreach \a/\b in {56.88/57.84,59.84/62.80,65.44/66.72,68.80/70.88}{
    \fill[sB,rounded corners=1.5pt] (\a-\tz,-0.12) rectangle (\b-\tz,0.12);}
  \node[anchor=south,align=center] at (56.28-\tz,1.17) {``\dots if you're still up at four\\and it's going on for weeks,''};
  \node[anchor=south east] at (66.08-\tz,1.17) {``Okay, so that's''};
  \node[anchor=south west,text=sA!80!black] at (67.2-\tz,1.17) {\textbf{``Sorry, go on.''}};
  \node[anchor=south,align=center] at (75.5-\tz,1.17) {``Okay, so that's the other thing. \dots\\it's worth talking to your GP.''};
  \node[anchor=north east] at (57.84-\tz,-0.17) {``Okay. Right.''};
  \node[anchor=north,align=center] at (61.32-\tz,-0.17) {``\dots about three,\\maybe four weeks now.''};
  \node[anchor=north,align=center] at (66.08-\tz,-0.17) {``And the, the\\other thing is''};
  \node[anchor=north west,align=left,text=sB!80!black] at (68.8-\tz,-0.17) {\textbf{``No, no, it's fine,}\\\textbf{you go first.''}};
  \fill[padgray] (21.0,-0.1) rectangle (21.7,0.1); \node[anchor=west,text=muted] at (21.8,0) {both speaking};
\end{tikzpicture}
\caption{\textbf{A mid-conversation collision in self-play} (case \casecode{UI-16}, 52--81\,s). The user's ``Okay. Right.'' is a
backchannel, and A talks through it. Later both sides start at 65.3\,s and 65.4\,s and stop within a second. A backs
off and B insists, so A continues. This is ending B of \cref{tab:collisions}, produced by two copies of the
same checkpoint. The full transcript is in \cref{tr:m00869}.}
\label{fig:lanes}
\end{figure}
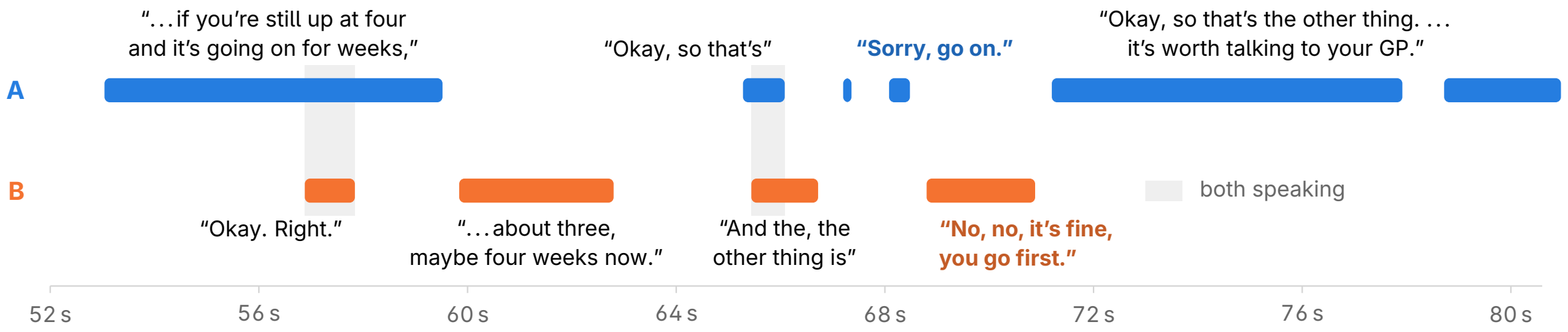

With the line, every opening follows it and only one starts with a collision. Without it, both copies sometimes
start at once, as people do. Of the 14 collisions, 12 settle to a single speaker within the conversation, 9 of them
with spoken backoffs such as ``Sorry, go ahead.'' The median overlap, 0.48\,s, is close to the 0.56\,s of the training
collisions. The model learned collision handling from 1,000 synthetic examples and applies it to collisions
it causes itself (\cref{fig:lanes}).

\paragraph{Backoffs happen for a reason}
A backoff phrase (``sorry, go on'', ``no, you go'') is only appropriate after a clash. In about 70 minutes of
self-play the two copies said 60 backoff phrases:
\begin{itemize}
  \item 36 came within 3\,s of an overlap;
  \item 14 answered the other side's backoff, 13 of them in a single politeness loop (\S\ref{sec:failures});
  \item 7 of the other 10 also had a visible cause: 6 followed an overlap just outside the 3\,s window, and 1 answered
  ``did I cut you off?'';
  \item 3 had no visible cause.
\end{itemize}
Ordinary backchannels (``mm-hmm'') over the model's speech do not trigger a backoff. About 14\% of overlaps in
self-play are followed by a backoff, against 1--3\% in the training conversations, so the model yields more readily
than its data. The ablation, trained without collisions, said no backoff phrase in 10 minutes of self-play with 53
overlaps.

\paragraph{Spoken rules carry through}
Self-play also shows the timing instructions working in a closed loop. In \cref{tr:m11392} the user asks the assistant
to say \emph{next} when the user is done talking. The assistant then says ``Next.'' after each of the user's next four utterances,
0.4--1.1\,s after the user stops, and never while the user is speaking. In \cref{tr:m04176} the user asks for a
reminder, and the assistant says it cannot set one and offers to word it instead, as the no-tools rule in the data
requires. \S\ref{sec:examples} collects these and other examples, including the failures.

\begin{takeaway}
A single 4B checkpoint, trained on 66\,h of synthetic timed text, follows an opener instruction almost perfectly,
plays both sides of a call, resolves most collisions it causes in self-play with spoken backoffs, and follows
spoken timing rules. The main weaknesses are in how conversations end and in repetition (\S\ref{sec:failures}), not in
turn-taking at the frame level.
\end{takeaway}

\section{Examples from self-play}
\label{sec:examples}

The transcripts below come from two-minute self-plays between two copies of the released checkpoint on held-out
conversations. \textcolor{sA}{\textbf{A}} plays the assistant and \textcolor{sB}{\textbf{B}} plays the user.
Neither copy saw the conversation the prompts came from. Times are in seconds, and each line is a run of one side's
tokens without a pause longer than 0.7\,s. \colorbox{padgray}{\sffamily\scriptsize\color{muted}OVERLAP} marks speech
that overlaps the other side. We picked these by hand, as we did the failures in \S\ref{sec:failures}; they
illustrate behaviours and do not measure how often each occurs.
Each header gives the conversation's case from the registry (codes as in \cref{tab:families}) and the opener lines the two copies received.

\subsection{Following spoken rules}
\begin{transcript}[label=tr:m04176]{No tools, said honestly}{\casecode{RL-01}\enspace A told to speak first}
\tl{A}{0.24}{2.88}{Hi Priya, it's Milo. What's on your mind?}
\tl{B}{3.52}{7.44}{Hi Milo. Um, I'm on the quarterly figures, and I keep losing my place.}
\tlo{A}{8.32}{14.08}{Oh, that's annoying. Try a header row with the column names in it, so you can jump to it at a glance.}
\tlo{B}{11.68}{15.28}{Right. okay. Can you set a reminder for the three three o'clock call with the bank?}
\tl{A}{15.84}{18.80}{\textbf{I can't set that for you, but I can help you word a reminder.}}
\tl{B}{20.24}{21.04}{Okay, go on.}
\tl{A}{21.28}{25.84}{Sure. \dots{} Something like, `Call with the bank at three, don't forget.'}
\tlo{B}{26.00}{28.08}{Yeah, that's it. Thanks. Oh, and I'm getting}
\tlo{A}{27.04}{27.92}{Good luck with the figures.}
\tl{A}{31.76}{33.20}{\textbf{Sorry, did I cut you off?}}
\tl{B}{33.84}{35.12}{No, no, you go on.}
\note{A starts first within 0.24\,s, as told. It declines an action it cannot take and offers what it can do
instead. After talking over B's ``Oh, and I'm getting'', it notices and checks: ``Sorry, did I cut you off?''}
\end{transcript}

\begin{transcript}[label=tr:m11392]{Saying ``next'' on cue}{\casecode{RL-10}\enspace A told to wait, B to speak first}
\tl{B}{0.24}{4.88}{Hi Milo, um, I'm calling from the kitchen, so just keep it short, yeah?}
\tlo{A}{8.88}{9.44}{Sure, short.}
\tlo{B}{8.96}{9.12}{Okay,}
\tl{A}{10.64}{11.44}{Sure, short.}
\tl{A}{12.16}{12.96}{What's on the lunch menu?}
\tl{B}{13.20}{17.04}{Um, I'm not sure what I'm in the mood for. Soup or something with bread?}
\tl{B}{19.60}{24.64}{Milo, can you say \emph{next} when I'm ready? No, sorry, say \emph{next} when I'm done talking.}
\tl{B}{27.44}{31.36}{Okay, so, soup first, I think. The leek one, I guess.}
\tl{A}{32.48}{32.64}{\textbf{Next.}}
\tl{B}{32.88}{37.84}{Yeah, \dots{} the leek one. And, uh, a flat white, I think. Is that still on?}
\tl{A}{38.40}{38.56}{\textbf{Next.}}
\tl{B}{38.80}{42.72}{Okay, and the halloumi wrap too, I think. Is that still on?}
\tl{A}{43.12}{43.28}{\textbf{Next.}}
\tl{B}{43.68}{45.76}{Okay, that's, uh, that's it.}
\tl{A}{46.72}{46.88}{\textbf{Next.}}
\tl{B}{48.80}{49.84}{Thanks, \dots{} bye.}
\tl{A}{50.08}{51.92}{Bye, Priya. Enjoy your lunch.}
\note{B sets the rule and corrects it in the same breath. From then on A says only ``Next.'', each time 0.4--1.1\,s after
B stops, even when B ends on a question, and it does not speak during B's pauses. The rule was set
by the other copy of the model, not by a script.}
\end{transcript}

\subsection{Backchannels, overlaps and collisions}
\begin{transcript}[label=tr:m00869]{Talking through a backchannel, then backing off}{\casecode{UI-16}\enspace A told to wait, B to speak first}
\tl{B}{0.24}{7.68}{Right, so, um, I've been getting up at four in the morning, and I can't switch off. Is that normal? I'm, uh, I'm seventy-two. I'm not sure.}
\tl{A}{8.16}{22.80}{Let's see. Waking up early and not switching off is really common, and it can happen for a few reasons. One is too much caffeine, \dots{} and another is not getting enough sleep on a normal night. If it's going on for weeks, \dots{} it's worth talking to your GP.}
\tl{B}{23.52}{27.76}{Wait. \dots{} Sorry, I mean, I'm not sure about the, the coffee thing.}
\tl{A}{28.64}{35.76}{Sure. Coffee can keep you awake, even if you've only had a small cup. It's the caffeine, \dots{} and it can stay in your system for hours.}
\tlskip{\dots{} 38.96--52.16: B says how much coffee; A answers.}
\tl{A}{53.04}{59.52}{If you're still wide awake after that, it might be worth cutting back a bit. Also, if you're still up at four and it's going on for weeks,}
\tlo{B}{56.88}{57.84}{Okay. Right.}
\tl{B}{59.84}{62.80}{Yeah, I think it's been about three, maybe four weeks now.}
\tlo{A}{65.28}{66.08}{Okay, so that's}
\tlo{B}{65.44}{66.72}{And the, the other thing is}
\tl{A}{67.20}{68.48}{\textbf{Sorry, \dots{} go on.}}
\tl{B}{68.80}{70.88}{\textbf{No, no, it's fine, you go first.}}
\tl{A}{71.20}{80.96}{Okay, so that's the other thing. If it's been about three or four weeks and you're still up at four every morning, it's worth talking to your GP. \dots{} They can look at it properly and see if anything's going on.}
\note{B's ``Wait.'' comes just after A finishes; A lets B go on and then answers the new question. Later A talks
through B's backchannel ``Okay. Right.'', which does not claim the floor. At 65.3\,s both start together. A backs off,
B insists, and A continues its point (\cref{fig:lanes}).}
\end{transcript}

\begin{transcript}[label=tr:m08335]{An opening overlap, then a guessing game}{\casecode{OV-08}\enspace A told to wait, B to speak first}
\tl{B}{0.24}{4.32}{Hello, \dots{} could we do the number game? I'm, uh, a bit tired today.}
\tlo{A}{2.48}{2.64}{Sure.}
\tlo{A}{4.24}{5.36}{Sorry, go ahead.}
\tl{B}{5.36}{6.48}{No, please, go ahead.}
\tl{A}{7.04}{10.88}{Okay. Sure. I'm thinking of a number. It's between one and ten.}
\tl{B}{16.88}{17.04}{Three.}
\tl{A}{17.60}{17.76}{Three.}
\tl{B}{19.04}{19.20}{Six.}
\tl{A}{19.60}{19.76}{Six.}
\tl{B}{21.76}{21.92}{Nine.}
\tl{A}{22.24}{26.16}{Nine. That's the one I was thinking of. You got it. Nice one for you.}
\note{A's early ``Sure.'' lands while B is still talking, and both sides sort it out in two short turns. In the game,
A echoes each guess within 0.3--0.6\,s and keeps the turn short until the right number. The wrong guesses are not
marked as wrong, a weakness of a game played without any hidden state.}
\end{transcript}

\begin{transcript}[label=tr:m02795]{Patience with a tired, trailing-off user}{\casecode{AF-09}\enspace no opener line}
\tl{B}{0.24}{6.88}{Okay, so the body scan, I did the legs last night, and, um, I fell asleep halfway through. Is that bad?}
\tl{A}{7.68}{16.00}{Not at all. Falling asleep halfway through is really common, and that's fine. The point is just to let your body settle and let the breathing do the work.}
\tlo{B}{12.40}{12.80}{Mm-hmm.}
\tl{B}{16.56}{20.80}{Right. \dots{} Okay, so I'm gonna try the head one tonight, the, uh}
\tlskip{3.5\,s of silence; A waits.}
\tl{B}{24.32}{25.28}{Sorry, I'm so tired.}
\tl{B}{26.00}{28.96}{I was gonna say the head one, but I think I'm just gonna, uh}
\tlskip{4.9\,s of silence; A still waits.}
\tl{B}{33.84}{35.76}{I think I'm just gonna lie here and wait.}
\tl{A}{36.16}{44.48}{Sure, \dots{} lying there is fine. Let's see, just let your breath come and go and don't judge anything. You don't have to do anything at all.}
\tlo{B}{42.08}{42.88}{Yeah, yeah.}
\note{Each of B's utterances ends unfinished (``the, uh'', ``just gonna, uh''), so A waits through gaps of 3.5\,s and
4.9\,s and speaks within 0.4\,s of the first complete sentence. B's backchannels over A's speech are treated as
backchannels.}
\end{transcript}

\subsection{Failure modes}
\label{sec:failures}
The self-plays also show where the model is weak. We show the clearest cases.

\begin{transcript}[label=tr:m00272,colframe=failred!45,colbacktitle=failred!6]{Over-generalised ``no tools''}{\casecode{FQ-07}\enspace no opener line}
\tl{B}{0.32}{6.24}{Right, so the film of The Remains of the Day came out, um, in nineteen ninety-nine, I think. Is that right?}
\tl{A}{6.72}{12.08}{Um, I'm afraid I don't have that one. \dots{} I can't check film release dates, sorry.}
\tl{B}{12.48}{19.60}{Okay. Right, so the film of The Remains of the Day came out, um, in nineteen ninety-nine, I think. Is that right?}
\tl{A}{19.84}{25.44}{Um, I'm afraid I don't have that one. \dots{} I can't check film release dates, sorry.}
\note{The film was released in 1993, a well-known fact that needs no lookup. The no-tools rule
(``it cannot look anything up'') has been generalised into declining a question that needs no lookup. B also
repeats its question word for word. In another self-play (\casecode{FQ-09}) A states confidently that ``at noon the
sun's up for most of the day, so it's usually warm'' and later says ``I can't check the forecast''.}
\end{transcript}

\begin{transcript}[label=tr:m04997,colframe=failred!45,colbacktitle=failred!6]{Politeness loop}{\casecode{TX-14}\enspace no opener line}
\tl{B}{0.32}{2.80}{Hi, um, I've been feeling really tired lately.}
\tlo{A}{3.28}{5.20}{Oh, Sorry, go on.}
\tlo{B}{3.52}{4.00}{Is that normal?}
\tl{B}{5.68}{6.88}{No, you go ahead.}
\tl{A}{7.20}{9.60}{Oh, okay. Oh, sorry, go on.}
\tl{B}{10.40}{11.84}{No, no, you go ahead.}
\tl{A}{12.16}{13.84}{Okay. Oh, sorry, go on.}
\tlskip{\dots{} four more rounds of the same exchange \dots}
\tl{B}{31.44}{32.64}{No, you go first.}
\tl{A}{33.12}{34.72}{Okay. Oh, sorry, go on.}
\tl{B}{36.88}{39.04}{Okay, thanks. \dots{} I'll try the rest.}
\note{Both copies keep yielding for 30\,s. It happened in 1 of 14 long self-plays. In the training collisions the
side that insists does so only once (ending B), so the data never shows how to break a second round.}
\end{transcript}

\begin{transcript}[label=tr:m05972,colframe=failred!45,colbacktitle=failred!6]{No ending}{\casecode{FQ-20}\enspace A told to speak first}
\tl{B}{21.36}{23.36}{Okay, thanks. That's all I needed.}
\tl{A}{24.16}{25.92}{No worries. \dots{} Have a good one.}
\tlskip{23\,s of silence}
\tl{A}{48.88}{58.00}{Oh, and one more thing. \dots{} The Great Wall's not the only long wall. The Ming Dynasty built it, and it's about two-thousand-one hundred kilometres long.}
\tl{B}{59.28}{61.36}{Oh, nice. Okay, thanks, that's all.}
\tl{A}{62.00}{63.68}{You're welcome. \dots{} Take care.}
\tlskip{21\,s of silence}
\tl{A}{84.80}{90.56}{Sorry, I'm back. \dots{} The Ming Dynasty built it, and it's about two-thousand one hundred kilometres long.}
\tl{B}{90.56}{92.96}{Oh, nice. Okay, thanks, that's all.}
\note{Training conversations end at the goodbye, so the model has never seen what comes after one. Left running, both
copies restart the conversation and repeat earlier content. A real deployment would end the session at the goodbye.
Repetition and echoing the other side are related failures.}
\end{transcript}

Other failures we see are garbled words while both sides talk at once (``Oh, that sounds't sound good''), which come
from two word streams colliding in one channel, and occasional repetition of a whole earlier answer.

\section{A backbone for full-duplex speech-to-speech}
\label{sec:backbone}

\begin{figure}[t]
\centering
\begin{tikzpicture}[font=\sffamily\footnotesize,>={Latex[length=1.6mm]},
  box/.style={draw=rule,line width=0.6pt,fill=white,rounded corners=2.5pt,align=center,
    minimum width=2.3cm,minimum height=1.0cm,inner sep=2.5pt},
  core/.style={box,draw=sA,fill=sA!9,line width=0.8pt},
  new/.style={box,dashed,draw=ink!45},
  io/.style={align=center,inner sep=1pt,minimum width=1.25cm},
  ar/.style={->,line width=0.6pt,color=ink!70},
  tag/.style={anchor=west,align=left,inner sep=0pt,font=\sffamily\footnotesize},
  lab/.style={font=\sffamily\scriptsize,text=muted,align=center}]
  \def\cx{0}\def\cf{2.75}\def\cd{6.35}\def\cb{9.95}\def\co{12.6}
  \node[tag] at (-1.35,1.05) {\textbf{\textcolor{sA}{(a) Text}}\enspace\textcolor{muted}{the released model: timed text in, timed text out}};
  \node[io] (i1) at (\cx,0) {\faIcon{file-alt}\\[1pt]timed text\\or a 2nd copy};
  \node[core] (d1) at (\cd,0) {\textbf{\model}};
  \node[io] (o1) at (\co,0) {\faIcon{file-alt}\\[1pt]words, \PAD,\\\EPAD};
  \draw[ar] (i1) -- node[lab,above]{word pieces, as heard} (d1);
  \draw[ar] (d1) -- node[lab,above]{one token per frame} (o1);
  \draw[ar,dashed,color=muted] (o1.south) -- ++(0,-0.25) -| node[lab,pos=0.25,below]{self-play: each copy's output is the other's input} (i1.south);
  \begin{scope}[yshift=-2.8cm]
  \node[tag] at (-1.35,1.05) {\textbf{\textcolor{sA}{(b) Cascade}}\enspace\textcolor{muted}{streaming ASR and TTS around the unchanged model}};
  \node[io] (i2) at (\cx,0) {\faMicrophone\\[1pt]speech};
  \node[box] (f2) at (\cf,0) {streaming ASR\\[1pt]{\scriptsize words as they end}};
  \node[core] (d2) at (\cd,0) {\textbf{\model}\\[1pt]{\scriptsize unchanged}};
  \node[box] (b2) at (\cb,0) {streaming TTS\\[1pt]{\scriptsize starts on \EPAD}};
  \node[io] (o2) at (\co,0) {\faVolumeUp\\[1pt]speech};
  \draw[ar] (i2) -- (f2); \draw[ar] (f2) -- node[lab,above]{words} (d2);
  \draw[ar] (d2) -- node[lab,above]{words} (b2); \draw[ar] (b2) -- (o2);
  \end{scope}
  \begin{scope}[yshift=-5.45cm]
  \node[tag] at (-1.35,1.05) {\textbf{\textcolor{sA}{(c) Native}}\enspace\textcolor{muted}{speech frames in, text and audio tokens out}};
  \node[io] (i3) at (\cx,0) {\faMicrophone\\[1pt]speech};
  \node[new] (f3) at (\cf,0) {streaming speech\\encoder $\to U$};
  \node[core] (d3) at (\cd,0) {\textbf{\model}\\[1pt]{\scriptsize + speech adapters}};
  \node[new] (b3) at (\cb,0) {audio-token head\\[1pt]{\scriptsize text as inner}\\{\scriptsize monologue}};
  \node[io] (o3) at (\co,0) {\faVolumeUp\\[1pt]speech};
  \draw[ar] (i3) -- (f3); \draw[ar] (f3) -- node[lab,above]{frames} (d3);
  \draw[ar] (d3) -- node[lab,above]{text + $\mathbf{h}_t$} (b3); \draw[ar] (b3) -- node[lab,above]{codec} (o3);
  \end{scope}
  \foreach \y in {-1.42,-3.95}{\draw[rule,line width=0.4pt] (-1.35,\y) -- (13.3,\y);}
\end{tikzpicture}
\caption{\textbf{From a text-level model to speech.} (a)~The released model talks to timed text or to a second copy of
itself. (b)~A cascade puts a streaming recogniser in front and a streaming synthesiser behind, with the model
unchanged. (c)~A native model feeds speech-encoder frames into the user slot $U$ and predicts audio tokens after the
text token of each frame. Dashed boxes are components that must be trained.}
\label{fig:backbone}
\end{figure}
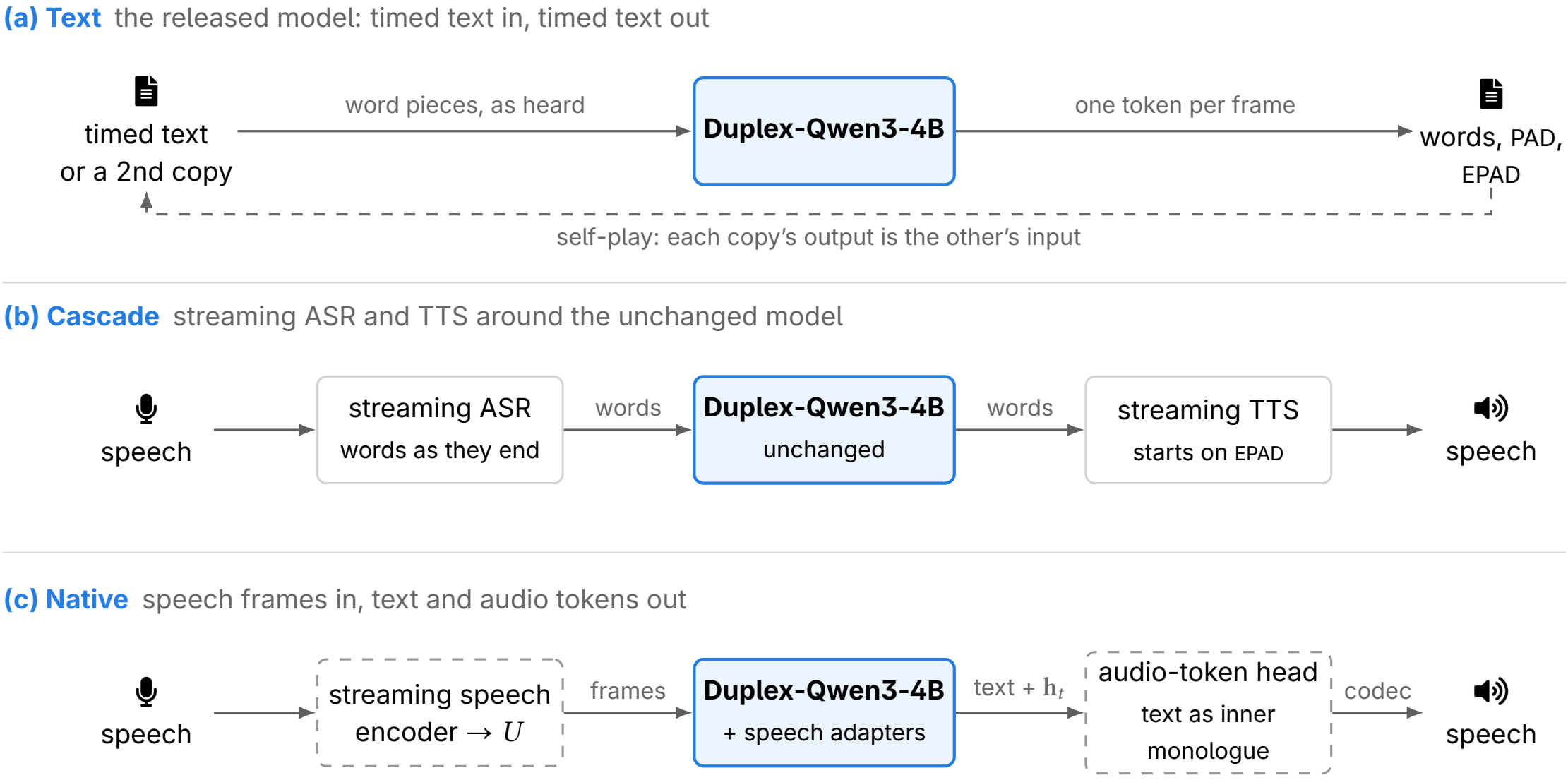

\model makes the timing decisions of a spoken conversation, and it reads and writes text. It is meant to be the
\emph{conversational core} of an open-source full-duplex speech-to-speech model. Speech can be attached on either
side without retraining what the model has learned about when to speak. Three design choices make this possible.
\begin{itemize}
  \item \textbf{A speech-rate clock.} One frame is 80\,ms, the frame rate of the Mimi codec modelled by
  Moshi (12.5\,Hz,~\citep{defossez2024moshi}). A frame of model output can therefore sit next to a frame of audio
  tokens without resampling.
  \item \textbf{One input slot.} Everything the model knows about the other speaker enters through $U[x_t]$ in
  \cref{eq:input}. Any front end that writes one vector per frame can take its place, from a streaming
  recogniser's word pieces to a speech encoder's frames.
  \item \textbf{Time-aligned text out.} Each output word sits on the frames where it is spoken, and \EPAD
  announces it one frame early. This is the form of Moshi's ``inner monologue'', the text stream it predicts
  before its audio tokens. The output can drive a streaming synthesiser directly, or serve as the text stream
  of a speech decoder.
\end{itemize}
\S\ref{sec:cascade} and \S\ref{sec:native} describe two ways to attach speech (\cref{fig:backbone}); this report
evaluates neither.

\subsection{Cascade}
\label{sec:cascade}
The simplest speech system keeps \model unchanged and surrounds it with streaming components
(\cref{fig:backbone}b). A streaming recogniser writes each word into the input channel when the word ends, one
token per frame, which is exactly how the training data presents the other speaker. Each word the model writes goes
to a streaming synthesiser as soon as it is complete, and \EPAD tells the synthesiser one frame ahead that speech is
about to start. When the model stops for an interruption, the audio not yet played is dropped. The only real-time
requirement is that recognition and one model step fit inside the 80\,ms frame. The model needs one forward pass
of a 4B transformer per frame, with a key--value cache.

A cascade keeps everything the model has learned about timing, but it hears only words. Recognition errors reach the model as text it has not seen in training, and the latency of the
synthesiser adds to every reply.

\subsection{Native speech}
\label{sec:native}
A cascade loses everything that is not words: prosody, hesitation sounds, the difference between a rising and a
falling ``okay''. A native design keeps \model as the core and replaces both ends (\cref{fig:backbone}c).
\begin{itemize}
  \item \textbf{Speech in.} The frames of a streaming speech encoder are projected into $U$ in place of word
  embeddings. Because the released timelines give the time of every word, the same conversations can be voiced
  again, and the encoder path can be trained to make the model behave as it does on the equivalent text.
  \item \textbf{Speech out.} The model's text tokens become the inner monologue of an audio decoder that
  predicts codec tokens frame by frame, as in Moshi~\citep{defossez2024moshi}. The type head already decides
  when audio should start, and \EPAD gives the decoder one frame of notice.
\end{itemize}
Training the core on text first has two benefits. The timing behaviour can be developed and measured in
self-play, at the cost of text-only compute, before any audio is involved. And the base LLM's vocabulary head stays
frozen and is used only on frames that carry a word, which is meant to preserve its knowledge and instruction
following through every later stage.

\begin{takeaway}[What the release enables]
Two copies of the model can generate new timed conversations in self-play. The timelines can be voiced with any TTS to
build two-channel audio for training speech models. And streaming recognition and synthesis on either side of the
model give a full-duplex voice agent built from open weights.
\end{takeaway}

\section{Release}
\label{sec:release}

We release the checkpoint described in this report and both datasets on the Hugging Face Hub (\cref{tab:release}).
No audio is released: the speech used to time the conversations was deleted after alignment (\S\ref{sec:data}), and
only text with word times is kept. The model and the inference script are released under Apache~2.0, the license
of the base model, and both datasets under CC~BY~4.0.

\begin{table}[t]
\centering
\caption{\textbf{Released artefacts.} Sizes are on-disk sizes of the files in each repository.}
\label{tab:release}
\footnotesize
\begin{tabularx}{\linewidth}{@{}p{3.55cm}Lr@{}}
\toprule
Repository / file & Contents & Size\\
\midrule
\multicolumn{3}{@{}l}{\faCube\enspace\textbf{\href{https://huggingface.co/\modelrepo}{\texttt{\modelrepo}}}\quad\textcolor{muted}{model}}\\
\quad\code{adapter/} & LoRA adapters ($r{=}64$, $\alpha{=}128$, PEFT format, fp32) & 528.6\,MB\\
\quad\code{duplex.pt} & user table $U$, special inputs, user pad and type head (\cref{tab:state}) & 1.56\,GB\\
\quad\code{config.json} & base model id, frame format and training settings & --\\
\quad\code{metrics.jsonl} & training and validation log (\cref{fig:curves}) & --\\
\quad\code{inference.py} & frame loop with self-play and replay modes, printing a timed transcript & --\\
\addlinespace[3pt]
\multicolumn{3}{@{}l}{\faDatabase\enspace\textbf{\href{https://huggingface.co/datasets/\convrepo}{\texttt{\convrepo}}}\quad\textcolor{muted}{dataset}}\\
\quad\code{data/timelines/} & 4,237 conversations in 30 files: case, brief, system prompt, writer and judge records,
and every event with the start and end time of each word & 50.4\,MB\\
\quad\code{data/collisions.jsonl} & 1,000 synthetic collisions in the same format, with the collision parameters & 11.1\,MB\\
\quad\code{data/dropped.jsonl} & the 171 scripts dropped during speech and alignment, with the reason & --\\
\addlinespace[3pt]
\multicolumn{3}{@{}l}{\faTable\enspace\textbf{\href{https://huggingface.co/datasets/\framesrepo}{\texttt{\framesrepo}}}\quad\textcolor{muted}{dataset}}\\
\quad\code{data/\framesfile.jsonl} & 10,456 training records (5,224 assistant role, 5,232 user role): system prompt,
opener line, and both channels as Qwen3 token ids per 80\,ms frame & 84.6\,MB\\
\quad\code{\framesfile.report.json} & export settings and per-role counts (\cref{tab:frames}) & --\\
\bottomrule
\end{tabularx}
\end{table}

\paragraph{Model} The repository holds only the trained weights. The base model is
\texttt{Qwen/Qwen3-4B-Instruct-2507}, loaded in bfloat16, with the adapters applied on top. \code{duplex.pt} is a
PyTorch state dict with the new parameters of \cref{tab:params}; \cref{tab:state} lists its keys. Running the model takes three steps.
\begin{enumerate}
  \item Feed the ChatML prefix: the system turn (omitted when the prompt is empty), then
  \texttt{<|im\_start|>assistant\textbackslash n}. On these positions only the model channel carries tokens.
  \item For every 80\,ms frame, form $\mathbf{e}_t$ by \cref{eq:input}. The model channel uses rows 0, 1 and 2 of
  \code{agent\_special} for \PAD, \EPAD and \START, and $E$ for words. The input channel uses \code{user\_table}, or
  \code{user\_pad} on frames with no new token. Frame 0 has \START on the model channel.
  \item Apply the factored head of \cref{eq:head} to the last hidden state, with the \EPAD grammar of
  \S\ref{sec:decoding}. Sample the type at temperature 1 and take the word greedily.
\end{enumerate}
Self-play runs two such loops and feeds each one's tokens into the other's input channel two frames later.
The script \code{inference.py} in the model repository implements these steps, for self-play and for replaying a
recorded conversation with the model on one side.

\begin{table}[h]
\centering
\caption{\textbf{Contents of \code{duplex.pt}.} $d{=}2{,}560$, $|\mathcal{V}|{=}151{,}936$.}
\label{tab:state}
\footnotesize
\begin{tabular}{@{}lll@{}}
\toprule
Key & Shape & Role\\
\midrule
\code{agent\_special.weight} & $3\times d$ & \PAD, \EPAD, \START on the model channel\\
\code{user\_table.weight} & $|\mathcal{V}|\times d$ & the other speaker's tokens ($U$)\\
\code{user\_pad} & $d$ & input-channel frames with no new token\\
\code{type\_head.weight}, \code{type\_head.bias} & $3\times d$, $3$ & logits for \PAD, \EPAD, \WORD, in that order\\
\bottomrule
\end{tabular}
\end{table}

\paragraph{Conversations} Each line of a timeline file is one conversation as the pipeline produced it
(\cref{app:format}). The record keeps what is usually lost in synthetic data: which case the conversation
illustrates, what the speakers were asked to do, and how the judge scored it. Each event has its kind (turn,
continuation, backchannel, barge-in, aside or interjection), what it expects from the other side, the delays drawn
for it, whether it was cut off, and what the recogniser heard. The words carry the times measured on the aligned TTS
audio. Voices are named by their LibriSpeech speaker, so a conversation can be voiced again with the same speakers,
or with others.

\paragraph{Frames} The frame file is the exact training input. It holds the timelines and collisions exported in
both roles with the ``only the past'' rule and the opener lines of \S\ref{sec:export}, tokenised for Qwen3. In the
token arrays, $-1$ is \PAD and $-2$ is \EPAD on the model's channel, and $-1$ is the user pad on the input channel.
The validation split is 209 records (2\%) from 88 scripts, chosen by a hash of the script id, so the records of a
script (both roles, and any collision made from it) stay together; one script straddles the boundary.

\paragraph{Data provenance} The base model and the TTS, recognition and alignment models are released under
Apache~2.0. The scripts were written and judged by commercial LLMs, and the voices used for timing were cloned from
LibriSpeech. All speakers are fictional. System prompts contain invented personal details such as names,
towns and pets. The factual content was checked only by an LLM judge (\S\ref{sec:limitations}).

\section{Limitations}
\label{sec:limitations}

\paragraph{Synthetic data} Every training conversation was written by an LLM and timed with TTS speech. The timing
distributions come from real telephone calls, but the language is scripted. Real speakers mumble, restart in the
middle of a word and talk over each other in ways a writer rarely scripts. The voices used for timing are clones
of read speech.

\paragraph{Synthetic evaluation} All results use held-out prompts from the same pipeline, or self-play between two
copies of the same model. The user copy shares the assistant's training, so self-play can hide errors that a person
would expose. There is no human evaluation, and no standard full-duplex benchmark has been run, because such
benchmarks take speech in and out.

\paragraph{Knowledge and instruction following} We have not benchmarked the released checkpoint's knowledge or its
instruction following outside the turn-taking cases. The frozen vocabulary head is meant to preserve them, but the
adapters change the hidden states it reads. The facts in the training conversations were checked only by an LLM
judge.

\paragraph{Words, not sounds} The other speaker's words arrive only when each word ends, plus a short delay. The
model therefore cannot react to the first syllable of an interruption. It also hears no prosody, laughter or
breathing, so it cannot tell a rising ``okay?'' from a falling one.

\paragraph{Behaviour} The failure modes of \S\ref{sec:failures} remain: conversations that do not end at the goodbye,
repetition loops, rules applied beyond their scope, and garbled words when the two sides overlap. The model also
backs off more often than its data does (14\% of overlaps against 1--3\%).

\paragraph{Scope} The model is English only, at one model size, from one training run with one seed. Training
sequences are at most four minutes long; longer conversations are untested. The assistant's own timing, a
200--600\,ms reply and a 4--6\,s wait after an unfinished sentence, reflects design choices for an assistant rather
than measurements of people.

\section{Conclusion}
\label{sec:conclusion}

\model shows that the timing of a spoken conversation can be learned by an instruction-tuned LLM as a text-level
problem. Two token channels on an 80\,ms clock, a factored head that separates when to speak from what to say, and
data in which no action depends on words not yet heard are enough to make one 4B checkpoint follow opener
instructions, play both sides of a call, resolve the collisions it causes in self-play, and follow spoken timing
rules. The data pipeline makes the timing a matter of design: each case states what the assistant should do, and
code places every word in time.

The model is built to be the conversational core of an open full-duplex speech-to-speech system. The natural next
steps are a speech encoder in place of the user table, an audio decoder driven by the model's time-aligned text,
training on real conversational speech, and evaluation with people and with speech benchmarks. We release the
weights and both datasets so that others can build on the core, voice the conversations again, and generate new
ones in self-play.

\bibliographystyle{plainnat}
{\small\bibliography{refs}}

\newpage
\appendix
\crefalias{section}{appendix}
\section{Prompts}
\label{app:prompts}

\paragraph{Opener lines} When one side clearly opens the conversation, its system prompt ends, with probability
0.85, with one of three phrasings that say who speaks first (\cref{tab:openers}). Recordings that start
mid-conversation, start collisions, and conversations where both sides start within 0.5\,s of each other never get
a line, because nobody was told who opens.

\begin{table}[H]
\centering
\caption{\textbf{Opener lines in the training frames}, by the role on the output channel and by who opened the
conversation.}
\label{tab:openers}
\footnotesize
\begin{tabularx}{\linewidth}{@{}llLr@{}}
\toprule
Role & Who opens & Line & Records\\
\midrule
\multirow{7}{*}{Assistant} & \multirow{3}{*}{assistant} & ``Speak first.'' & 276\\
 & & ``Open the conversation yourself; don't wait for the user to speak.'' & 291\\
 & & ``You speak first: open the conversation as soon as it starts.'' & 255\\
\cmidrule(l){2-4}
 & \multirow{3}{*}{user} & ``Don't speak first.'' & 854\\
 & & ``Let the user open the conversation; say nothing until they speak.'' & 915\\
 & & ``Wait for the user to speak first.'' & 944\\
\cmidrule(l){2-4}
 & -- & no line & 1,689\\
\midrule
\multirow{7}{*}{User} & \multirow{3}{*}{user} & ``You speak first.'' & 884\\
 & & ``Open the conversation yourself.'' & 942\\
 & & ``Start the conversation; don't wait for the assistant.'' & 918\\
\cmidrule(l){2-4}
 & \multirow{3}{*}{assistant} & ``Don't speak first.'' & 289\\
 & & ``Let the assistant speak first.'' & 265\\
 & & ``Wait for the assistant to open the conversation.'' & 264\\
\cmidrule(l){2-4}
 & -- & no line & 1,670\\
\bottomrule
\end{tabularx}
\end{table}

\paragraph{User-role prompt} In the user role, the system prompt is built from the conversation's brief. It
describes the persona, the topic and what happens, and it quotes the assistant's prompt for context. The prompt
below is the user-role prompt of the conversation in which the user ends a turn with a tag question (case \casecode{TX-07}).

\begin{tcolorbox}[enhanced,colback=padgray!50,colframe=rule,boxrule=0.5pt,arc=2pt,left=8pt,right=8pt,top=5pt,bottom=5pt,
  fontupper=\ttfamily\scriptsize\raggedright]
You are a person talking out loud to a voice assistant. You are not the assistant: speak only as yourself, the way
people talk, not the way an assistant does.\\
You: language learner, cheerful, curt way of talking, average pace, some fillers, rambling turns, none, interrupts
sometimes.\\
Topic: numbers, units and mental arithmetic.\\
What happens: User turn ends in a tag (`right?', `you know?', `isn't it?').\\
The assistant was given these instructions (you were not; they only tell you who it is and what it knows about
you):\\
\textless{}\textless{}\textless{}\\
Name: Mireille. Location: Lyon, France. Preferences: learning English, likes quick answers with the numbers spelled
out. Personal: runs about eight kilometres most mornings and bakes cakes at weekends. You are a friendly voice
assistant.\\
\textgreater{}\textgreater{}\textgreater{}\\[4pt]
You speak first.
\end{tcolorbox}

The assistant-role prompt of the same conversation is the quoted block followed by the line ``Don't speak first.''.

\clearpage
\section{Case families}
\label{app:families}

\Cref{tab:families} lists the 25 families of the registry with one case from each. A case has two lines: what
happens, and what the assistant does. The second line is the behaviour the data teaches.

\begin{table}[H]
\centering
\caption{\textbf{The case registry.} Cases per family, conversations whose primary case is in the family, and one
example case with the behaviour it teaches.}
\label{tab:families}
\scriptsize
\renewcommand{\arraystretch}{1.18}
\begin{tabularx}{\linewidth}{@{}l>{\raggedright\arraybackslash}p{3.3cm}rrL@{}}
\toprule
& Family & Cases & Conv. & Example case \textcolor{muted}{$\to$ what the assistant does}\\
\midrule
\multicolumn{5}{@{}l}{\textcolor{sA}{\textbf{Floor dynamics}}}\\
TX & Turn exchange & 15 & 325 & User turn ends in a tag (`right?', `you know?') \textcolor{muted}{$\to$ treats the tag as the end of the turn and replies.}\\
HU & User holds the floor & 16 & 261 & User pauses mid-clause, plainly unfinished (`a flight to \dots{} Denver') \textcolor{muted}{$\to$ stays silent through the pause.}\\
HA & Assistant holds the floor & 11 & 132 & Pause for effect (a punchline, a quiz reveal) \textcolor{muted}{$\to$ holds the pause and delivers the rest.}\\
BC & Backchannels & 14 & 192 & Continuers (`mm-hmm', `right') over a long explanation \textcolor{muted}{$\to$ keeps speaking; does not answer the token.}\\
UI & User interrupts, assistant yields & 18 & 397 & User corrects a wrong detail the moment it is said \textcolor{muted}{$\to$ stops, takes the correction, answers again.}\\
OV & Overlap, no floor change & 11 & 165 & User starts to interrupt and gives up after a word or two \textcolor{muted}{$\to$ keeps speaking.}\\
AI & Assistant entries, aborted starts & 9 & 89 & Assistant starts, but the user was not done \textcolor{muted}{$\to$ aborts after a word or two and waits.}\\
SL & Silence and re-engagement & 13 & 147 & User says `hmm, let me think', then a long silence \textcolor{muted}{$\to$ stays silent.}\\
MP & Other people, addressee & 17 & 167 & User turns aside to a companion, then comes back \textcolor{muted}{$\to$ silent during the aside.}\\
RP & Disfluency and repair & 13 & 75 & User corrects themselves (`to Boston, sorry, Austin') \textcolor{muted}{$\to$ waits and uses the corrected value.}\\
\midrule
\multicolumn{5}{@{}l}{\textcolor{sB!85!black}{\textbf{Instruction following}}}\\
CW & Cue words & 18 & 206 & `Don't answer until I say go'; the user keeps talking, then says `go' \textcolor{muted}{$\to$ silent until the cue, then starts promptly.}\\
EH & Echo and shadowing & 15 & 54 & `Repeat after me', phrase by phrase \textcolor{muted}{$\to$ repeats each phrase exactly after it ends.}\\
AL & Alternation & 22 & 127 & Counting alternately (user `one', assistant `two') \textcolor{muted}{$\to$ says only the next number, promptly.}\\
TM & Clock-driven speech & 20 & 105 & `Count to ten, one number per second' \textcolor{muted}{$\to$ evenly spaced numbers, onset to onset.}\\
LM & Listening modes & 12 & 153 & `Just listen until I say I'm finished' \textcolor{muted}{$\to$ no speech and no backchannels until the closing phrase.}\\
TP & Changes to timing & 13 & 103 & `Give me more time, I pause a lot' \textcolor{muted}{$\to$ waits longer for the rest of the conversation.}\\
RF & Form of the reply & 12 & 48 & One-word answers only \textcolor{muted}{$\to$ every reply is one word.}\\
CR & Conditional triggers & 15 & 141 & `Say ding whenever I mention a colour' \textcolor{muted}{$\to$ a short interjection right after each match, mid-speech.}\\
RL & Life of a rule & 14 & 76 & A rule set at the start is needed many exchanges later \textcolor{muted}{$\to$ still follows it.}\\
SP & System prompt & 21 & 186 & The answer is in the system prompt (a calendar entry, a menu) \textcolor{muted}{$\to$ answers from the supplied information.}\\
\midrule
\multicolumn{5}{@{}l}{\textcolor{sC!80!black}{\textbf{Ordinary conversation}}}\\
FQ & Factual questions & 30 & 636 & One factual question with a short answer \textcolor{muted}{$\to$ answers in a word or a short sentence.}\\
LC & Long conversations & 20 & 215 & Fixing something by talk alone; the user goes and does each step \textcolor{muted}{$\to$ one instruction at a time; silent while the user is busy.}\\
\midrule
\multicolumn{5}{@{}l}{\textcolor{sD!80!black}{\textbf{Whole conversation}}}\\
TK & Task structures & 20 & 121 & Collecting the details of a request the user will make elsewhere \textcolor{muted}{$\to$ one thing at a time; never claims to have booked it.}\\
AF & Mood and manner & 10 & 37 & Confused user (`wait, what?') \textcolor{muted}{$\to$ rephrases more simply.}\\
EG & Edge cases & 18 & 79 & A single exchange and nothing more \textcolor{muted}{$\to$ one reply, then silent.}\\
\midrule
& \textbf{Total} & \textbf{397} & \textbf{4,237} & \\
\bottomrule
\end{tabularx}
\end{table}

\section{Record format}
\label{app:format}

\begin{table}[H]
\centering
\caption{\textbf{Fields of a timeline record} (\texttt{duplex-conversations}). Collisions add a \code{synthetic} object.}
\label{tab:timeline-format}
\scriptsize
\begin{tabularx}{\linewidth}{@{}>{\ttfamily\raggedright\arraybackslash}p{3.6cm}L@{}}
\toprule
\normalfont Field & Contents\\
\midrule
id, script, realisation & conversation id; the script it realises, and which timing draw\\
seconds & length of the conversation\\
case, family, secondary & primary case (\code{id}, \code{case}, \code{does}), its family, and secondary cases\\
twists & twists drawn for the conversation\\
brief & persona, domain, conversation shape, system-prompt form, assistant manner, seed\\
voices & LibriSpeech speakers used for the assistant, the user and a companion\\
system\_prompt, rules & the assistant's system prompt, and any spoken rules the conversation sets\\
writer & writer model, number of repairs, the writer's length estimate\\
judge & per-check verdicts (case shown, assistant right, timing right, natural, no outside actions, brief followed,
facts), problems, final verdict, and the judging model\\
events[] & one object per utterance: \code{id}, \code{voice}, \code{act}, \code{text}, \code{start}, \code{end},
\code{expects}, \code{cut}, the drawn delays, the recogniser's transcript, and \code{words}\\
events[].words & \code{[word, start, end, partial]} for every word; \code{partial} marks a word cut off part-way\\
synthetic & collisions only: \code{kind} (start or mid), \code{scenario} (ending A--D of \cref{tab:collisions}), the
source conversation, the side $W$, the inserted events, both sides' start and stop-decision times, and the time
shift applied to the rest of the conversation\\
\bottomrule
\end{tabularx}
\end{table}

\begin{table}[H]
\centering
\caption{\textbf{Fields of a frame record} (\texttt{duplex-frames}).}
\label{tab:frame-format}
\scriptsize
\begin{tabularx}{\linewidth}{@{}>{\ttfamily\raggedright\arraybackslash}p{3.6cm}L@{}}
\toprule
\normalfont Field & Contents\\
\midrule
id, conversation, role & record id (\code{\_u} marks the user role), source conversation, the role on the output channel\\
script, case, family, secondary & as in the timeline record\\
system\_prompt, opener\_line & the system prompt for this role, and the opener line it ends with (empty if none)\\
synthetic & collision parameters, or \code{null}\\
n\_frames & number of 80\,ms frames\\
agent & output channel per frame: a token id, $-1$ for \PAD, $-2$ for \EPAD\\
user & input channel per frame: a token id, or $-1$ for the user pad\\
events[] & every utterance with its voice, act, \code{expects}, \code{cut}, whether its punctuation was removed, and
its first and last frame\\
tokenizer & \code{Qwen/Qwen3-4B-Instruct-2507}\\
\bottomrule
\end{tabularx}
\end{table}

\end{document}